\documentclass[11pt]{article}

\usepackage[utf8]{inputenc}
\usepackage[T1]{fontenc}
\usepackage{lmodern}
\usepackage[margin=1in]{geometry}
\usepackage{amsmath,amssymb}
\usepackage{graphicx}
\usepackage{booktabs}
\usepackage{makecell}
\usepackage[numbers,sort&compress]{natbib}
\usepackage{xcolor}
\usepackage{url}
\usepackage[colorlinks=true,linkcolor=blue!50!black,citecolor=blue!50!black,urlcolor=blue!50!black]{hyperref}
\usepackage{microtype}

\graphicspath{{figures/}}

\title{Frozen Reflexes and Episodic Subgoals:\\
Zero-Shot Hierarchical Control with a Compact JEPA}
\author{Olivier Sagit\\
\small Independent researcher\\
\small\texttt{olivier.sagit@gmail.com}}
\date{December 2026}

\begin{document}
\maketitle

\begin{abstract}
Can compact latent prediction, learned motor reflexes and episodic planning be decoupled without
sacrificing zero-shot transfer? We study this question with OS-JEPA, a modular agent trained in
MiniGrid exclusively in empty rooms, with no demonstrations, no hand-coded navigation rules and no
test-time weight updates, and find that its reference controller never needs the predictor at
control time. A reward-free world model pairs a patch encoder with a gated local predictor
(60{,}680 weights on RGB images). A simplified anticipatory classifier system (ACS2-ego) learns
27 to 35 readable egocentric rules by trial and error in a small empty room, then freezes them.
An episodic graph assigns adjacent subgoals to these frozen reflexes and triggers a generic
interaction primitive without object labels. On five fresh seeds, evaluated with success criteria
fixed in advance, the agent solves 100\% of test episodes on all eight non-FourRooms tasks and
reaches 64.0\% (symbolic) and 66.8\% (RGB) on FourRooms, whereas a PPO baseline and a frozen
LeJEPA (SIGReg) + PPO baseline trained on the same empty room remain at 0.0\% on all DoorKey and
Unlock tasks. The only active neural module is the 7{,}760-weight RGB encoder. Ablations show that
a one-step predictor prior degrades control, whereas a softly localised egocentric state removes
classifier fragility. Accurate latent prediction and effective control are therefore distinct
properties: on safe worlds without costly contact, frozen reflexes and episodic memory suffice,
and prediction should matter in risky worlds or imagined rollouts. Full-grid observations,
grid-specific engineering and non-matched baseline budgets define the scope of these results.
\end{abstract}

\section{Introduction}
\label{sec:introduction}

Joint-embedding predictive architectures (JEPA) learn representations by predicting future latents
rather than reconstructing pixels \cite{lecun2022path,assran2023self,bardes2024revisiting}.
Action-conditioned variants extend this principle to planning by forecasting the consequences of
candidate actions \cite{sobal2025learning,zhou2025dinowm,assran2025vjepa}. Yet accurate latent
prediction and reliable control are distinct goals: a dynamics model can outperform persistence by
a wide margin while its residual errors still mislead a planner. We examine this boundary in a
fully observed MiniGrid benchmark using a compact, modular architecture whose learned and
hand-designed parts can be inspected and ablated independently.

\paragraph{Compact latent prediction.}
Our first component pairs a tile-wise patch encoder with a gated local predictor inspired by
neural cellular automata, totalling 75{,}168 weights on symbolic grids and 60{,}680 on RGB images.
The encoder is trained first via inverse dynamics; the predictor then learns five-step open-loop
latent dynamics on top of the frozen encoder. Both models beat persistence on changing cells across
all evaluated rooms. In a separate fixed-budget predictor comparison on a shared frozen symbolic
encoder, the gated local predictor achieves substantially lower error than an untuned Transformer.
We present this as exploratory fixed-budget evidence rather than a universal claim that local
updates dominate attention.

\paragraph{Automatically learned, readable reflexes.}
Our second component is a frozen Learning Classifier System (LCS): a small population of
condition, action and anticipated-effect rules with learned values. Our reference System~1 is a
simplified ACS2 \cite{stolzmann2000introduction,butz2002algorithmic,butz2002anticipatory} trained
by trial and error on adjacent subgoals in Empty-Random-$5{\times}5$, with no manually authored
navigation rules. Its input encodes the subgoal relative to the agent's heading, yielding 27 to 35
compact rules that remain frozen at evaluation time. We also evaluate continuous-input XCSR
\cite{wilson2000get} as a representation comparison on the same discrete navigation actions.

\paragraph{Zero-shot transfer through episodic subgoals.}
Our third component is a System~2 episodic graph rebuilt from scratch in each episode. It tracks
visited and blocked cells inferred directly from the latent grid and feeds adjacent subgoals to
System~1. When a forward step is blocked by a salient cell, a generic interaction primitive tries
the same actions without reading semantic object labels. We adopt the System~1/System~2
terminology as an architectural metaphor \cite{kahneman2011thinking} rather than a biological
claim. With all neural weights and classifier rules frozen, the controller transfers zero-shot
from empty-room training to larger rooms, corridors, keys and locked doors. Five fresh training
seeds confirm the selected configuration under success criteria fixed in advance. Note that the nine-world
benchmark includes the Empty-$8{\times}8$ world-model training room alongside eight unseen tasks.

\paragraph{Separating prediction from control.}
Ablations reveal two decisive mechanisms. First, the reference controller relies on the encoder,
System~1, System~2 and generic interaction, but \emph{never calls the predictor at control time}.
Adding a one-step obstacle prior from the predictor lengthens paths and reduces FourRooms success.
Second, replacing a hard allocentric pose with a softly localised egocentric state eliminates
classifier fragility on RGB inputs under the same reward and subgoal recipe. The paper therefore
contributes two distinct results, a modular zero-shot control result and a compact latent
prediction result, together with clear evidence that predictor training neither improves the
already frozen encoder nor drives the observed transfer.

\section{Related work}
\label{sec:related}

\paragraph{JEPA and compact world models.}
I-JEPA \cite{assran2023self} and V-JEPA \cite{bardes2024revisiting} established joint-embedding
prediction for images and video, while V-JEPA~2 \cite{assran2025vjepa} and DINO-WM
\cite{zhou2025dinowm} apply action-conditioned latent dynamics to planning. PLDM
\cite{sobal2025learning} studies compact models trained on reward-free offline data, close to our
setting. Our world model follows a two-phase JEPA-style recipe: inverse dynamics trains the
encoder, and a forward predictor then learns on its frozen latents. Consequently, the perception
used by the controller comes from inverse-dynamics training rather than forward prediction.

Local weight-shared updates connect our predictor to neural cellular automata
\cite{mordvintsev2020growing}, with a gated residual parameterisation that biases static cells
toward persistence. Section~\ref{sec:duel} evaluates this predictor family at a fixed low-data
budget without separately isolating locality, gating and optimisation. VICReg
\cite{bardes2022vicreg} regularises the symbolic encoder, whereas RGB training uses a local
isometry objective; its robust log-cosh prediction loss shares motivation with bounded predictive
regulation in ReJEPA \cite{lin2026rejepa}. Unlike test-time adaptation approaches such as AdaJEPA
\cite{wang2026adajepa}, our reference weights remain strictly frozen during evaluation.

\paragraph{Classifier systems and temporal abstraction.}
Learning classifier systems originate with Holland \cite{holland1978cognitive}. ZCS and XCS
\cite{wilson1994zcs,wilson1995classifier,butz2001algorithmic} learn condition--action rules,
XCSR extends inputs to continuous domains \cite{wilson2000get}, and ACS2 adds anticipated
effects \cite{stolzmann2000introduction,butz2002algorithmic,butz2002anticipatory}. Our reduced
ACS2 uses exact conditions with no don't-care symbols and no genetic generalisation, building on
earlier work in modular robotics \cite{sagit2004robotique} and the \texttt{symbion} library
\cite{sagit2026symbion}.

System~2 connects to topological memory \cite{savinov2018semi}, search over replay buffers
\cite{eysenbach2019search} and temporal abstraction via options \cite{sutton1999between}. Unlike
learned hierarchical planners \cite{hafner2022deep}, our subgoal selector is hand-designed, the
graph is rebuilt per episode over positions read from the latent grid, and failed moves directly
mark cells as blocked.

\section{Reference architecture and learning}
\label{sec:method}

\begin{figure}[t]
  \centering
  \includegraphics[width=\linewidth]{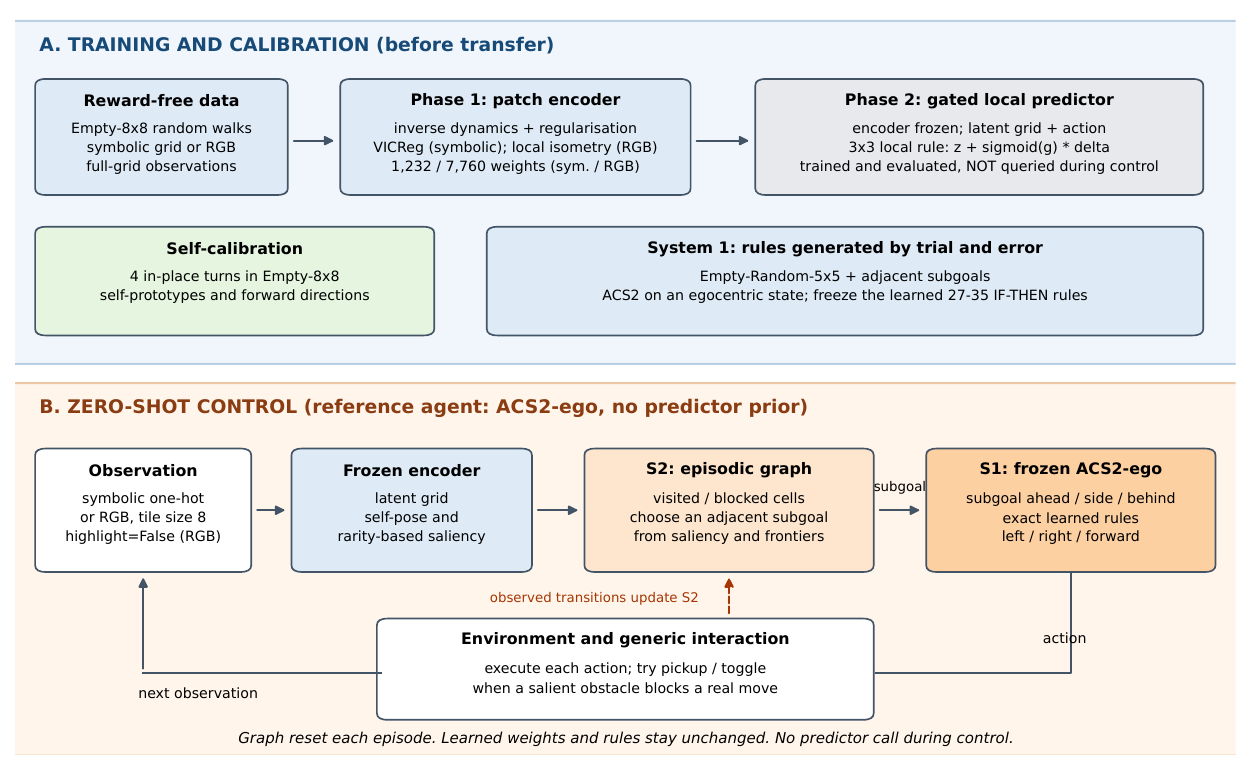}
  \caption{Reference architecture: separate training and zero-shot control. The encoder and
  predictor are learned in sequence on Empty-$8{\times}8$; ACS2-ego learns adjacent-subgoal
  reflexes in Empty-Random-$5{\times}5$. During control, the encoder and rules are frozen and
  the graph is rebuilt per episode. The predictor is not queried by the reference controller.}
  \label{fig:arch}
\end{figure}

Figure~\ref{fig:arch} illustrates the separation between offline learning and zero-shot control.
The world model trains on reward-free random walks in Empty-$8{\times}8$, while System~1 trains
independently on adjacent subgoals in Empty-Random-$5{\times}5$. After calibration, every learned
weight and rule is frozen. At control time, only the encoder executes as a neural network; latent
perception, System~2, System~1 and the interaction primitive select actions. The forward predictor
is evaluated independently as a dynamics model; Appendix~\ref{app:initial} documents the initial
configuration that queried it as an obstacle prior.

\subsection{Observations and the compact world model}

The agent receives the full top-down MiniGrid observation \cite{chevalierboisvert2023minigrid}
rather than the default partial view, with grid height $H$ and width $W$. Symbolic inputs are
$o_t\in\{0,1\}^{21\times H\times W}$ with one-hot channels for 11 object types, 6 colours and
4 states. RGB inputs render the same full grid via \texttt{RGBImgObsWrapper(tile\_size=8)} with
\texttt{highlight=False}; disabling the rotating field-of-view highlight alters rendering only,
leaving dynamics, rewards and step limits unchanged.

The encoder $E_\theta$, with learned weights $\theta$, maps each observation to a spatial latent
grid
\begin{equation}
 z_t=E_\theta(o_t)\in\mathbb{R}^{C\times H\times W},\qquad C=16.
\end{equation}
On symbolic grids, $E_\theta$ applies two $1{\times}1$ convolutions (1{,}232 weights). On RGB
images, it first embeds each $8{\times}8$ tile independently with a stride-8 convolution followed
by $1{\times}1$ layers (7{,}760 weights). Neither encoder mixes information across cells, which
preserves single-tile objects and supports arbitrary grid sizes without resizing.

The action-conditioned predictor $P_\psi$, with weights $\psi$, applies a gated residual update:
\begin{equation}
 (g_t,\Delta_t)=F_\psi([z_t;e(a_t)]),\qquad
 \hat z_{t+1}=P_\psi(z_t,a_t)=z_t+\sigma(g_t)\odot\Delta_t.
 \label{eq:predictor}
\end{equation}
Here $a_t$ is the navigation action, $e(a_t)$ is its learned embedding broadcast across the grid,
$[\,;\,]$ denotes channel concatenation, $F_\psi$ is a convolutional network, $g_t$ and
$\Delta_t$ are gate logits and candidate updates matching the shape of $z_t$, $\sigma$ is the
logistic sigmoid, and $\odot$ denotes element-wise multiplication. Small gate values attenuate
updates on static tiles. The symbolic predictor uses a $3{\times}3$ output head (73{,}936
weights), whereas the RGB predictor uses separate $1{\times}1$ heads (52{,}920 weights) and a
different initialisation (Appendix~\ref{app:training}). Together, the world models contain
75{,}168 symbolic and 60{,}680 RGB weights, excluding the non-neural controller components.

\paragraph{Two-phase learning.}
World-model trajectories are collected via reward-free random walks over the three navigation
actions
\begin{equation}
 \mathcal{A}=\{\textsc{left},\textsc{right},\textsc{forward}\}.
\end{equation}
In Phase~1, the encoder trains by inverse dynamics to predict the action taken between consecutive
frames. The symbolic encoder is regularised with VICReg variance and covariance terms, whereas the
RGB encoder uses motion-weighted pooling and a local pixel-to-latent isometry loss. In Phase~2,
the encoder is frozen and the predictor trains on five-step open-loop rollouts, feeding its own
predicted latents back as inputs. Full training losses, budgets and modality details appear in
Appendix~\ref{app:training}. Because the encoder is already frozen before Phase~2 begins,
predictor training cannot alter the representation used for control.

\paragraph{Why inverse dynamics rather than a joint latent-prediction loss.}
When an encoder and a predictor are trained jointly on latent prediction alone, mapping every
observation to the same latent makes prediction trivially perfect. Joint-embedding methods
prevent this representation collapse with explicit regularisers such as VICReg
\cite{bardes2022vicreg} or SIGReg \cite{balestriero2025lejepa}. Training the encoder first by
inverse dynamics rules out complete collapse by construction, since a constant latent cannot
identify the action taken, and inverse-dynamics accuracy reaches 100\% in our runs. VICReg
variance and covariance terms are kept only as auxiliary regularisers on symbolic grids. This
objective does not prevent dimensional collapse: effective ranks remain between 1.2 and 1.8
out of 16 channels (Appendix~\ref{app:cost}), a limitation we report rather than resolve.

\subsection{Latent perception and calibration}

The controller extracts its own position, heading and salient targets directly from $z_t$,
without accessing object labels or simulator coordinates. Self-calibration occurs once in the
empty training room: four in-place rotations identify four orientation prototypes
$p_d\in\mathbb{R}^C$ ($d\in\{0,1,2,3\}$), selecting the cell with the largest latent change on
symbols and requiring four distinct views on RGB. Forward steps from the room centre then bind
each orientation to a grid displacement vector $v_d\in\mathbb{R}^2$.

System~2 reads a discrete pose given by the cell and orientation closest to a self-prototype,
while System~1 uses a softly localised pose. Writing $z_t[:,i,j]$ for the latent at row $i$ and
column $j$, we compute
\begin{equation}
 w_{ij}=\frac{\exp(-20\min_d\|z_t[:,i,j]-p_d\|_2)}
 {\sum_{i',j'}\exp(-20\min_d\|z_t[:,i',j']-p_d\|_2)},\qquad
 \bar\pi=\sum_{i,j}w_{ij}(i,j).
 \label{eq:softpose}
\end{equation}
Here $i',j'$ index all grid cells, $\|\cdot\|_2$ is the Euclidean norm, and $\bar\pi$ is the
weighted position. The soft self-vector $\bar z=\sum_{i,j}w_{ij}z_t[:,i,j]$ yields orientation
weights proportional to $\exp(-20\|\bar z-p_d\|_2)$, whose weighted sum of $v_d$, normalised to
unit length, defines the heading $h\in\mathbb{R}^2$.

Saliency is defined as rarity in latent space, discounted near the agent's self-prototypes. For
each cell $(i,j)$, let $r_{ij}$ be its mean distance to its $k=\max(3,\lfloor HW/8\rfloor)$
nearest neighbours. Its saliency is
\begin{equation}
 s_{ij}=r_{ij}\big(1-\exp(-3\min_d\|z_t[:,i,j]-p_d\|_2)\big).
\end{equation}
Among the five highest-scoring cells, up to three exceeding $s_{ij}\geq0.35$ are kept as targets.
This purely geometric rarity filter highlights keys, doors and goals without semantic labels.

\subsection{System 1: automatically learned egocentric rules}
\label{sec:s1}

System~1 maps an adjacent subgoal to a navigation action. Let $\delta\in\mathbb{R}^2$ be the
displacement from $\bar\pi$ to the subgoal, $u=\delta/\|\delta\|_2$ its unit direction when
nonzero, and $h^\perp$ the heading rotated by $90^\circ$. The reference controller encodes
\begin{equation}
 \sigma_{\rm ego}=\big(\operatorname{sgn}_{0.5}(u\cdot h),
                    \operatorname{sgn}_{0.5}(u\cdot h^\perp)\big),\qquad
 \operatorname{sgn}_{0.5}(x)=
 \begin{cases}1&x>0.5,\\-1&x<-0.5,\\0&\text{otherwise.}\end{cases}
 \label{eq:ego}
\end{equation}
The two dot products capture forward/backward and lateral alignment, with zero displacement
mapped to $(0,0)$. We refer to the resulting exact-rule controller as \emph{ACS2-ego}.

Each rule stores an exact condition, an action, an anticipated state transition, a learned return
estimate and an anticipation quality. New rules are generated automatically whenever no existing
rule anticipates an observed transition, producing an interpretable reflex population without
hand-written navigation policies. The state encoding, intrinsic reward, action set and update
mechanism are specified by design (Appendix~\ref{app:s1updates}).

System~1 trains for 600 episodes of at most 30 actions in Empty-Random-$5{\times}5$ with
exploration probability 0.2 and randomly sampled adjacent interior subgoals. Letting $D_t$ be the
Manhattan distance to the subgoal and $b_t\in\{0,1\}$ indicate subgoal completion, the intrinsic
reward is
\begin{equation}
 r_t=b_t-0.02(1-b_t)+0.1(D_t-D_{t+1}),
\end{equation}
with bootstrapping halted upon completion. All rules are then frozen without conditional
retraining. Across all development and prospective runs, the learned population comprises 27 to
35 rules and passes the 16-neighbour-state verification check in Appendix~\ref{app:s1updates}.

\subsection{System 2 and generic interaction}
\label{sec:s2}

System~2 builds an episodic graph indexed by grid positions decoded from latent perception. It
tracks visited cells $V$, blocked cells $B$ and salient cells $T$ on which interaction has
already been tried. Whenever a forward action leaves the observed self-position unchanged, the
front cell is marked blocked directly from observation, with no dynamics prediction required.
The graph and sets reset at the start of every episode while all neural weights and System~1
rules remain frozen.

At each step, System~2 first looks for a reachable salient cell outside $T\cup V$ and uses
breadth-first search over visited unblocked cells to issue an adjacent subgoal along a shortest
path. For a blocked salient target, it navigates to an adjacent visited cell before attempting
to step into the target. When no salient target is immediately reachable, it selects an unvisited,
unblocked frontier cell $f$ adjacent to $V$ by minimising
\begin{equation}
 \operatorname{score}(f)=d_G(f)+1.5\min_{s\in S}\|f-s\|_1,
 \label{eq:frontier}
\end{equation}
where $d_G(f)$ is the graph distance from the agent, $S$ is the current set of salient targets,
and $\|\cdot\|_1$ is Manhattan distance (the second term is omitted if $S$ is empty). System~1
executes the chosen adjacent subgoal, paired with an anti-oscillation rule that prevents
immediately reversing a rotation.

\begin{figure}[t]
  \centering
  \includegraphics[width=\linewidth]{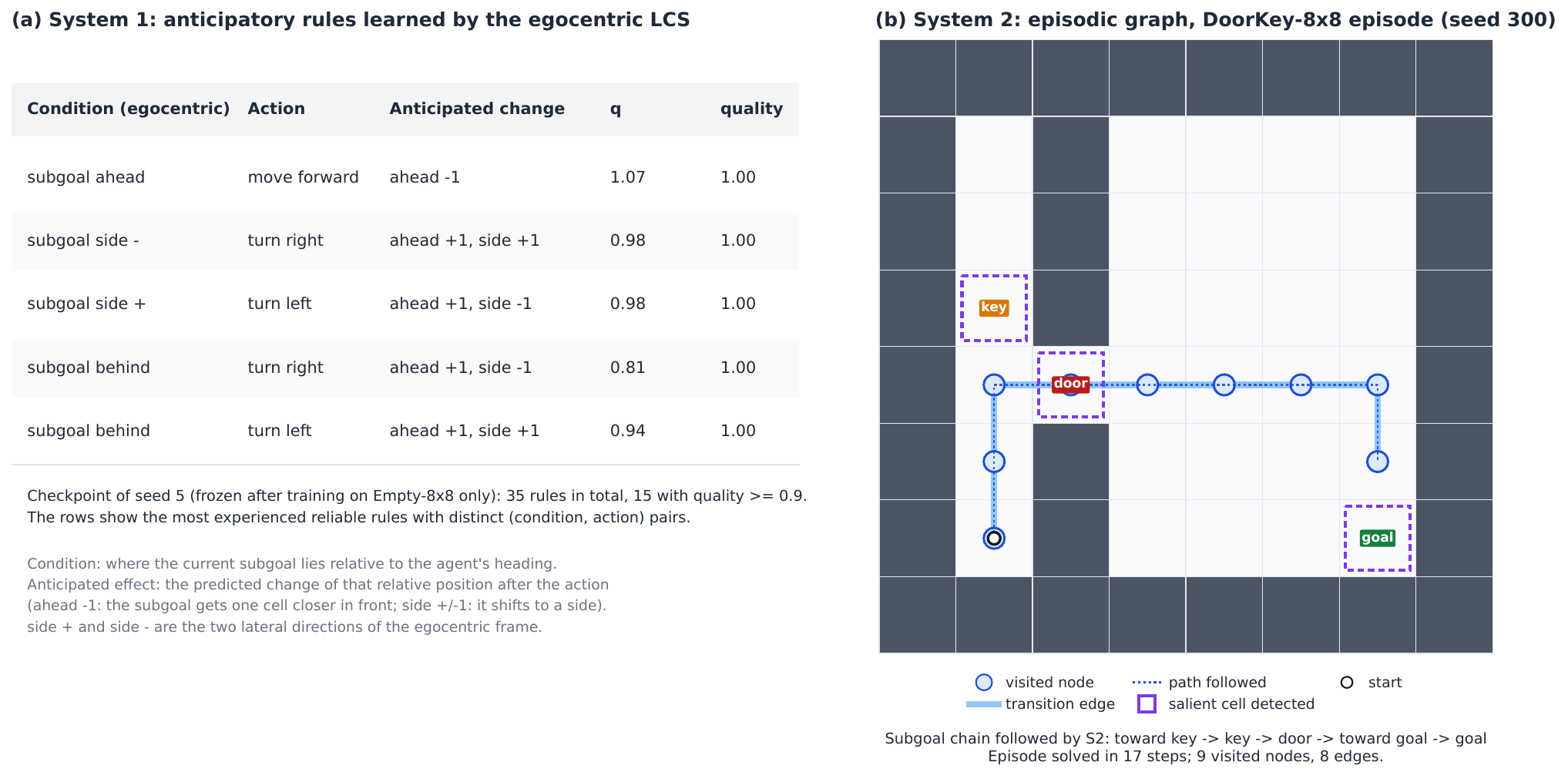}
  \caption{Inspectable zero-shot decision making on an unseen DoorKey-$8{\times}8$ episode
  (RGB, seed~5). Left: five representative rules from the 35 automatically learned, frozen
  ACS2-ego reflexes, mapping egocentric subgoal alignment to navigation actions with learned
  returns and anticipation quality. Right: the episodic System~2 graph built online during the
  episode (9 nodes, 8 edges), chaining subgoals toward the key, through the door and to the goal
  without object labels or hand-written navigation rules.}
  \label{fig:transparent}
\end{figure}

If a forward move fails against a salient cell not in $T$, a generic interaction primitive tries
\textsc{pickup} followed by \textsc{toggle}. A resulting latent change exceeding 0.1 in Euclidean
norm reopens the cell and resets $T$; otherwise the cell is recorded in $T$. Although no rule
names keys, doors or goals, selecting these two MiniGrid actions and the graph heuristics
represents domain-specific engineering rather than general-purpose learned manipulation.
Figure~\ref{fig:transparent} illustrates the resulting transparent decision loop on an unseen
DoorKey-$8{\times}8$ RGB episode, showing five of the 35 learned ACS2-ego rules alongside the
episodic graph constructed online.

\section{Experimental protocol}
\label{sec:protocol}

\begin{figure}[t]
  \centering
  \includegraphics[width=\linewidth]{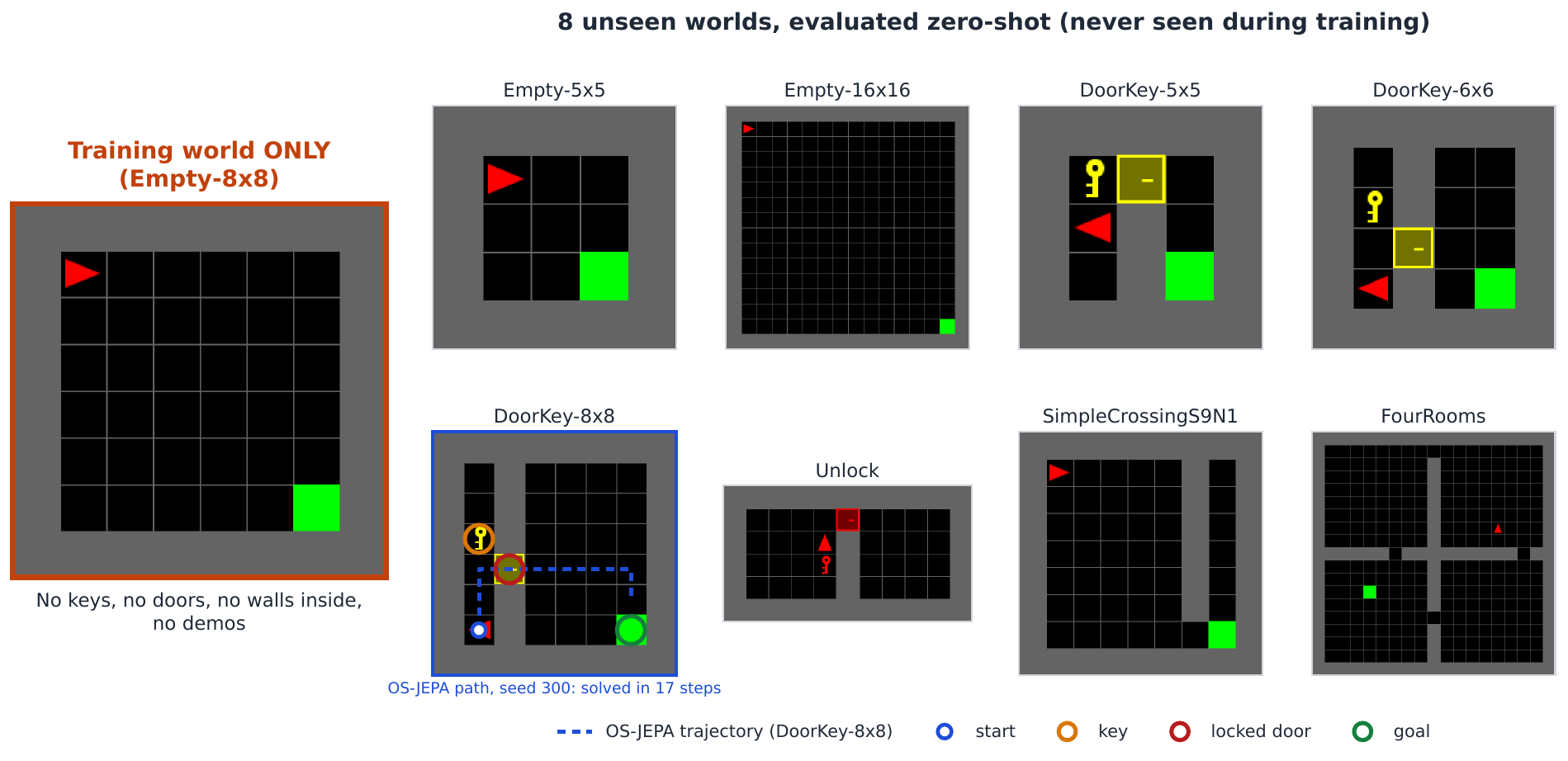}
  \caption{Overview of the nine-world MiniGrid zero-shot benchmark rendered in RGB
  (\texttt{highlight=False}). Left: Empty-$8{\times}8$, the sole world-model training room.
  Right: the eight unseen evaluation worlds spanning room scaling, locked doors, corridors and
  multi-room layouts, together with an executed OS-JEPA RGB trajectory on DoorKey-$8{\times}8$
  that picks up the key, unlocks the door and reaches the goal in 17 steps.}
  \label{fig:worlds}
\end{figure}

\paragraph{Development and prospective confirmation.}
Our deterministic nine-world MiniGrid zero-shot benchmark uses five development training seeds
(0--4), each fixing data collection, network initialisation, rule learning and policy randomness.
Every agent is evaluated on the same 50 environment seeds (300--349) across nine MiniGrid tasks
(Figure~\ref{fig:worlds}). All actions count toward the native environment step limits, including
\textsc{pickup} and \textsc{toggle}, and success is defined as receiving a positive reward. Runs
execute on CPU with two threads and reproduce the archived episode traces deterministically.

Development ablations on seeds 0--4 led us from an initial allocentric ACS2 agent with a
one-step predictor prior to the reference ACS2-ego controller without prior. We then evaluated
this reference configuration unchanged on five fresh training seeds (5--9) over the same 50
test layouts. Before running seeds 5--9, three confirmation criteria were fixed in advance and recorded in the
project documentation:
\begin{itemize}
 \item C1: System~1 passes the 16-state neighbour check on all five seeds;
 \item C2: mean success is at least 95\% on each of the eight non-FourRooms tasks;
 \item C3: without the prior, mean successful-episode length is no larger on DoorKey-$8{\times}8$
       and SimpleCrossing, and FourRooms success is no lower, than with the prior.
\end{itemize}
Each criterion targets one claim. C1 checks the building block: for every combination of the
four headings and the four adjacent subgoals, the frozen rules must select \textsc{forward} when
the subgoal is ahead and a rotation otherwise. C2 checks zero-shot transfer; the 95\% threshold
tolerates seed-level noise, and FourRooms is excluded because development runs had already
identified it as the main residual failure. C3 checks the ablation claim conservatively:
removing the predictor prior must not make control worse. The selected configuration was
committed before execution (commit \texttt{2654fbb}, Appendix~\ref{app:prospective}).
Because test layouts are shared with development, this protocol provides prospective confirmation
across fresh training seeds rather than a blind evaluation on untouched test layouts.

\paragraph{Reporting and uncertainty.}
We report mean success and standard deviation across the five training seeds. Appendix tables
also include descriptive 95\% Wilson intervals pooled across episodes, except on Empty tasks
where fixed start and goal layouts mean intervals are taken over training seeds. Because
evaluation episodes are paired across agents and deterministic policies can produce identical
traces across seeds, pooled intervals are descriptive rather than tests of independent trials.
Successful-episode lengths are conditioned on solved episodes, and a privileged shortest-path
oracle is used solely for post-hoc failure analysis, never by the controller.

\paragraph{Fixed-budget predictor comparison and RL baselines.}
The fixed-budget predictor comparison (Section~\ref{sec:duel}) is a separate three-seed Apple
MPS study on symbolic Empty-$8{\times}8$ trajectories, independent of the deterministic control
benchmark. For external baselines, PPO is trained with environment reward on Empty-$8{\times}8$
and evaluated zero-shot on the same MiniGrid test episodes. A second baseline pretrains a frozen
RGB encoder with an action-conditioned LeJEPA (SIGReg) objective before training the same PPO
head family on its latents (Section~\ref{sec:ppo}). Because training budgets and architectural
priors differ across methods, these baselines contextualise transfer rather than forming a
budget-matched ranking.

\section{Results}
\label{sec:experiments}

\subsection{Fixed-budget predictor comparison: compact latent prediction}
\label{sec:duel}

For each of three seeds (42, 123, 7), we train and freeze a shared symbolic encoder, then train
three candidate predictors on the same pool of 80 Empty-$8{\times}8$ random-walk episodes for
300 Adam updates (batch size 64, learning rate $2\cdot10^{-3}$, five-step open-loop loss).
Evaluation uses 40 held-out episodes; each predictor samples its own evaluation windows, and
Apple MPS execution is not bit-reproducible.

The three candidates are a gated residual local predictor (Gated), an ungated residual local
predictor (Conway, referring to a learned convolutional update rather than the binary Game of
Life rule), and a two-layer residual Transformer with learned positional embeddings. All three
include a residual connection from the previous latent. Gated shares the RGB predictor
architecture but trains here on symbolic latents under a separate budget, distinct from the
symbolic world-model predictor used in the main benchmark (Appendix~\ref{app:training}).

\begin{table}[t]
 \centering
 \caption{Fixed-budget predictor comparison: prediction error divided by persistence error,
 mean $\pm$ sample standard deviation over three seeds. Shared encoder and trajectory pools,
 separately sampled windows; one symbolic training room, no zero-shot test.}
 \label{tab:duel}
 \small
 \begin{tabular}{lrccc}
\toprule
Predictor & params & pred/copy $t{+}1$ & pred/copy $t{+}5$ & train time (s) \\
\midrule
Gated & 52{,}920 & 0.0097 $\pm$ 0.0069 & 0.0250 $\pm$ 0.0175 & 4.2 \\
Conway & 51{,}880 & 0.0670 $\pm$ 0.0658 & 0.1472 $\pm$ 0.1609 & 3.6 \\
Transformer & 73{,}704 & 0.5922 $\pm$ 0.0523 & 0.5865 $\pm$ 0.0318 & 12.5 \\
\bottomrule
\end{tabular}

\end{table}

\begin{figure}[t]
 \centering
 \includegraphics[width=0.75\linewidth]{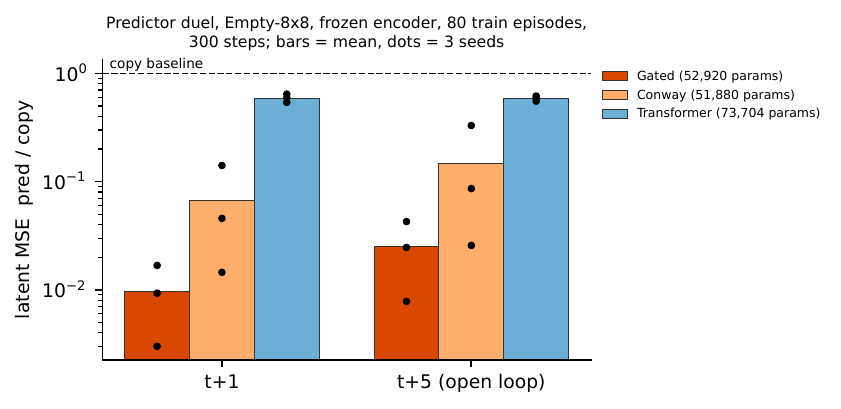}
 \caption{Fixed-budget predictor comparison at a low-data budget. Dots show individual seeds.}
 \label{fig:duel}
\end{figure}

At this budget, Gated reaches mean error/persistence ratios of 0.0097 at one step and 0.0250 at
five steps, compared with 0.5922 and 0.5865 for the Transformer (Table~\ref{tab:duel},
Figure~\ref{fig:duel}). The resulting ratios of mean errors are approximately 61 at one step and
23 at five steps; against ungated Conway, the one-step ratio is about 7 (0.0670 versus 0.0097).
Table~\ref{tab:duel} reports sample standard deviations, whereas the archived terminal log printed
population standard deviations.

While Gated achieves the lowest error under these conditions, this exploratory study tests a
single room, three seeds and an untuned Transformer (73{,}704 weights versus 52{,}920 for Gated,
without learning-rate search or warm-up, and bound to the training grid size by learned
positions). Architecture, initialisation and optimisation vary together, so establishing a
general learning-curve advantage requires a broader budget-controlled study.

\subsection{Prediction quality of the benchmark world models}
\label{sec:wmq}

A useful dynamics model must outperform persistence, particularly on cells that actually move.
Starting from $\hat z_t=z_t$, we unroll predicted latents using ground-truth actions and define
the horizon-$k$ error-to-persistence ratio
\begin{equation}
 \rho_k=
 \frac{\operatorname{mean}_{i,j}\|\hat z_{t+k}[:,i,j]-z_{t+k}[:,i,j]\|_2^2}
 {\operatorname{mean}_{i,j}\|z_t[:,i,j]-z_{t+k}[:,i,j]\|_2^2},
\end{equation}
aggregated over held-out random-walk windows. Values below 1 beat copying the initial latent. We
also evaluate $\rho_k$ restricted to changing cells satisfying
$\|z_{t+k}[:,i,j]-z_t[:,i,j]\|_2>0.05$.

\begin{table}[t]
 \centering
 \caption{Symbolic benchmark world model: error/persistence, all cells / changing cells, means
 over five seeds. Empty-$8{\times}8$ is the training environment, with held-out trajectories.}
 \label{tab:wm}
 \small
 \begin{tabular}{lccccc}
\toprule
Environment & t+1 & t+2 & t+3 & t+4 & t+5 \\
\midrule
Empty-8x8 (train) & 0.042 / 0.008 & 0.047 / 0.017 & 0.047 / 0.017 & 0.051 / 0.018 & 0.057 / 0.019 \\
Empty-16x16 & 0.031 / 0.003 & 0.039 / 0.008 & 0.041 / 0.010 & 0.049 / 0.010 & 0.058 / 0.010 \\
DoorKey-8x8 & 0.453 / 0.068 & 0.597 / 0.152 & 0.633 / 0.166 & 0.712 / 0.201 & 0.769 / 0.220 \\
FourRooms & 0.398 / 0.016 & 0.691 / 0.045 & 0.771 / 0.059 & 0.902 / 0.071 & 1.068 / 0.079 \\
\bottomrule
\end{tabular}

\end{table}

Across all four evaluated worlds, the symbolic world model beats persistence on changing cells
through five open-loop steps (Table~\ref{tab:wm}), with analogous RGB measurements in
Table~\ref{tab:wmrgb}. Global scene accuracy is harder: at five steps over all cells in
FourRooms, the ratio rises above persistence (1.068 symbolic, 1.454 RGB), even though
changing-cell ratios remain low (0.079 and 0.170). Residual drift on unseen static structure
therefore accumulates even when local motion is predicted accurately, reinforcing why prediction
accuracy should be assessed independently of downstream control.

\subsection{Reference control and prospective confirmation}
\label{sec:reference}
\label{sec:prospective}

\begin{table}[t]
 \centering
 \caption{Success (\%, mean $\pm$ standard deviation over five training seeds, 50 test episodes
 each). Reference: ACS2-ego without predictor prior. Development seeds 0--4 selected the
 configuration; fresh seeds 5--9 confirm it under criteria fixed in advance. PPO alone uses symbolic
 input; LeJEPA (SIGReg) + PPO uses a frozen RGB encoder. Both baselines use development seeds
 0--4 and a different training budget from OS-JEPA. All columns share the environment test seeds,
 and Empty tasks have a single test layout.}
 \label{tab:reference}
 \resizebox{\linewidth}{!}{\begin{tabular}{lccccccccc}
\toprule
& \multicolumn{2}{c}{Symbolic reference} & \multicolumn{2}{c}{RGB reference} & \multicolumn{2}{c}{PPO alone, symbolic} & \multicolumn{2}{c}{LeJEPA (SIGReg) + PPO, RGB} & \\
\cmidrule(lr){2-3}\cmidrule(lr){4-5}\cmidrule(lr){6-7}\cmidrule(lr){8-9}
Environment & dev. 0--4 & fresh 5--9 & dev. 0--4 & fresh 5--9 & sampled & argmax & sampled & argmax & Random \\
\midrule
Empty 5x5 & 100.0 $\pm$ 0.0 & 100.0 $\pm$ 0.0 & 100.0 $\pm$ 0.0 & 100.0 $\pm$ 0.0 & 100.0 $\pm$ 0.0 & 60.0 $\pm$ 54.8 & 14.0 $\pm$ 31.3 & 0.0 $\pm$ 0.0 & 42.0 $\pm$ 6.2 \\
Empty 8x8 & 100.0 $\pm$ 0.0 & 100.0 $\pm$ 0.0 & 100.0 $\pm$ 0.0 & 100.0 $\pm$ 0.0 & 100.0 $\pm$ 0.0 & 100.0 $\pm$ 0.0 & 100.0 $\pm$ 0.0 & 20.0 $\pm$ 44.7 & 24.0 $\pm$ 9.3 \\
Empty 16x16 & 100.0 $\pm$ 0.0 & 100.0 $\pm$ 0.0 & 100.0 $\pm$ 0.0 & 100.0 $\pm$ 0.0 & 59.2 $\pm$ 54.1 & 0.0 $\pm$ 0.0 & 84.8 $\pm$ 25.4 & 0.0 $\pm$ 0.0 & 11.2 $\pm$ 5.9 \\
DoorKey 5x5 & 100.0 $\pm$ 0.0 & 100.0 $\pm$ 0.0 & 90.8 $\pm$ 20.6 & 100.0 $\pm$ 0.0 & 0.0 $\pm$ 0.0 & 0.0 $\pm$ 0.0 & 0.0 $\pm$ 0.0 & 0.0 $\pm$ 0.0 & 8.4 $\pm$ 3.8 \\
DoorKey 6x6 & 100.0 $\pm$ 0.0 & 100.0 $\pm$ 0.0 & 100.0 $\pm$ 0.0 & 100.0 $\pm$ 0.0 & 0.0 $\pm$ 0.0 & 0.0 $\pm$ 0.0 & 0.0 $\pm$ 0.0 & 0.0 $\pm$ 0.0 & 7.2 $\pm$ 3.3 \\
DoorKey 8x8 & 100.0 $\pm$ 0.0 & 100.0 $\pm$ 0.0 & 100.0 $\pm$ 0.0 & 100.0 $\pm$ 0.0 & 0.0 $\pm$ 0.0 & 0.0 $\pm$ 0.0 & 0.0 $\pm$ 0.0 & 0.0 $\pm$ 0.0 & 2.8 $\pm$ 3.9 \\
Unlock & 98.0 $\pm$ 4.5 & 100.0 $\pm$ 0.0 & 100.0 $\pm$ 0.0 & 100.0 $\pm$ 0.0 & 0.0 $\pm$ 0.0 & 0.0 $\pm$ 0.0 & 0.0 $\pm$ 0.0 & 0.0 $\pm$ 0.0 & 5.2 $\pm$ 5.0 \\
SimpleCrossing S9N1 & 100.0 $\pm$ 0.0 & 100.0 $\pm$ 0.0 & 100.0 $\pm$ 0.0 & 100.0 $\pm$ 0.0 & 11.2 $\pm$ 6.6 & 3.2 $\pm$ 2.7 & 7.6 $\pm$ 2.2 & 0.4 $\pm$ 0.9 & 6.4 $\pm$ 4.8 \\
Four Rooms & 67.6 $\pm$ 3.3 & 64.0 $\pm$ 0.0 & 66.8 $\pm$ 1.1 & 66.8 $\pm$ 1.1 & 4.8 $\pm$ 2.3 & 2.4 $\pm$ 0.9 & 4.0 $\pm$ 2.4 & 2.0 $\pm$ 0.0 & 3.2 $\pm$ 3.0 \\
\bottomrule
\end{tabular}
}
\end{table}

\begin{figure}[t]
 \centering
 \includegraphics[width=\linewidth]{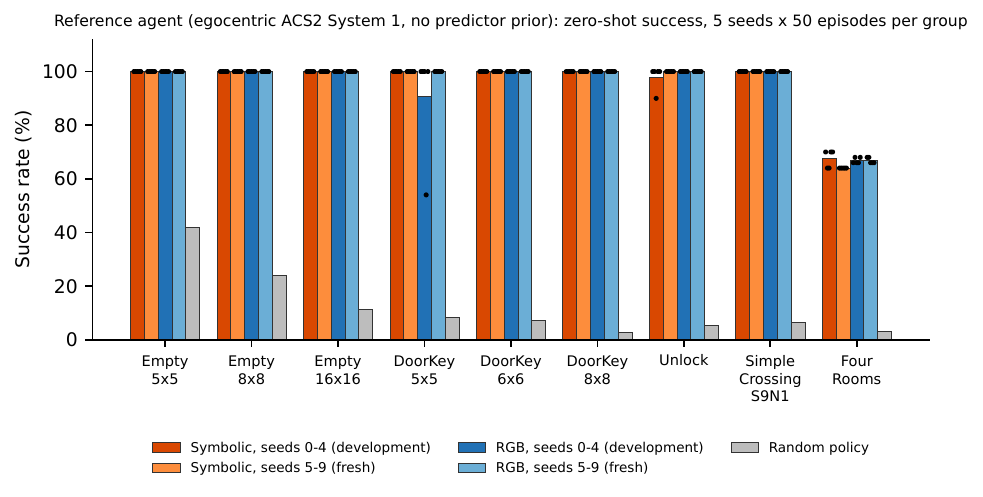}
 \caption{Reference controller across development and fresh training seeds. Dots show individual
 seeds; shared test layouts limit independence across measurements.}
 \label{fig:reference}
\end{figure}

On the five fresh training seeds, the reference ACS2-ego controller achieves 100.0\% success on
every test episode across all eight non-FourRooms tasks in both symbolic and RGB modalities
(Table~\ref{tab:reference}, Figure~\ref{fig:reference}). On FourRooms, it reaches 64.0\%
symbolically and 66.8\% on RGB (the 70.0\% symbolic figure in Appendix~\ref{app:prospective}
belongs to XCSR without prior, not ACS2-ego). Every reference System~1 population passes the
16-state check with 27 to 35 automatically learned rules. Mean successful path lengths on fresh
seeds are 24.0 symbolic / 23.8 RGB steps on DoorKey-$8{\times}8$, and 40.8 / 43.2 on
SimpleCrossing.

Development seeds (0--4) reveal two small residual exceptions: 98.0\% on symbolic Unlock and
90.8\% on RGB DoorKey-$5{\times}5$, where one seed solves 27 of 50 episodes. That RGB failure
affects all tested System~1 variants identically, indicating a perception issue upstream of rule
selection.

All three criteria fixed in advance (C1--C3) are satisfied for both ACS2-ego and XCSR without prior
in both modalities (Appendix~\ref{app:prospective}). On symbolic inputs without prior, all five
fresh seeds produce identical traces and path lengths within each controller configuration,
reflecting training consistency on shared test layouts rather than independent generalisation
samples; RGB traces still vary across seeds on six of the nine worlds.

\subsection{Ablations: representation, prediction and the control modules}
\label{sec:abl2}

\paragraph{Softly localised egocentric state removes classifier fragility.}
The initial allocentric ACS2 controller succeeds on only three of five RGB training seeds; in
both failing seeds, a single erroneous neighbour-state action causes navigation loops. By
contrast, ACS2-ego and XCSR pass the 16-state check on all five seeds while sharing the exact
same adjacent-subgoal setup, $-0.02$ step penalty, subgoal-terminal bootstrapping and return-only
RGB action selection. The improvement therefore does not stem from changing the reward recipe.
Because ACS2-ego combines soft localisation with an egocentric projection (whereas allocentric
ACS2 uses a hard pose and different training random streams), we attribute the gain to the
\emph{softly localised egocentric representation} as a whole rather than to coordinate frame
alone. Full development ablations appear in Appendix~\ref{app:initial}.

XCSR processes a continuous version of the same egocentric input and achieves similar
performance, using 39 to 60 rules across all deterministic campaigns (45 to 57 on fresh seeds).
It shows no established advantage over the more compact ACS2-ego on these grids, and both
controllers output the same three discrete navigation actions.

\paragraph{The one-step predictor prior degrades control.}
Removing the predictor's one-step obstacle prior from fresh ACS2-ego seeds shortens mean
successful episodes from 57.1 to 24.0 steps on symbolic DoorKey-$8{\times}8$ and from 74.5 to
43.2 steps on RGB SimpleCrossing, while raising FourRooms success from 59.2\% to 64.0\%
symbolically and from 49.2\% to 66.8\% on RGB. Path lengths can occasionally increase on tasks
where removing the prior solves additional harder episodes, so lengths must be read alongside
success rates.

A diagnostic on the initial symbolic configuration explains the mechanism: 26.6\% of predicted
blocked marks in DoorKey-$8{\times}8$ fall on free cells, alongside 7.2\% in SimpleCrossing and
5.7\% in FourRooms (measured as proportions of predicted-blocked marks). These false alarms
penalise valid frontiers and trigger costly detours, whereas an actual wall bump costs only a
single action in MiniGrid. Removing the prior removes the sole control-time call to the
predictor, establishing that the reported zero-shot control does not rely on imagined rollouts.

\paragraph{Role of the episodic graph and generic interaction.}
Module ablations re-run on the final reference agent with the same frozen checkpoints
(Table~\ref{tab:ablationref} in Appendix~\ref{app:initial}) confirm the functional roles of both
modules. With System~1 alone, aiming the frozen egocentric rules directly at the most salient
cell, the agent still solves every empty room but drops to 6.0\% (symbolic) and 4.4\% (RGB) on
SimpleCrossing and to 36.0\% and 34.8\% on FourRooms, versus 100\% and 64.0 to 66.8\% with the
graph. Removing generic interaction leaves these worlds unchanged but drops DoorKey and Unlock
from 100\% to 0\%. The earlier ablations of the initial configuration (Table~\ref{tab:ablation})
show the same pattern.

\subsection{PPO and LeJEPA (SIGReg) + PPO: transfer from one empty room}
\label{sec:ppo}

To benchmark monolithic reinforcement learning under the same single-room training regime, we
train a PPO baseline \cite{schulman2017proximal} on the full symbolic one-hot grid with all
seven MiniGrid actions. Three convolutional layers followed by adaptive average pooling to
$4{\times}4$ (193{,}736 weights) handle arbitrary grid sizes without resizing. Five seeds train
on Empty-$8{\times}8$ for 200{,}000 rewarded interactions and are evaluated greedily and by
sampling with no weight updates (Appendix~\ref{app:repro}).

\begin{figure}[t]
  \centering
  \includegraphics[width=\linewidth]{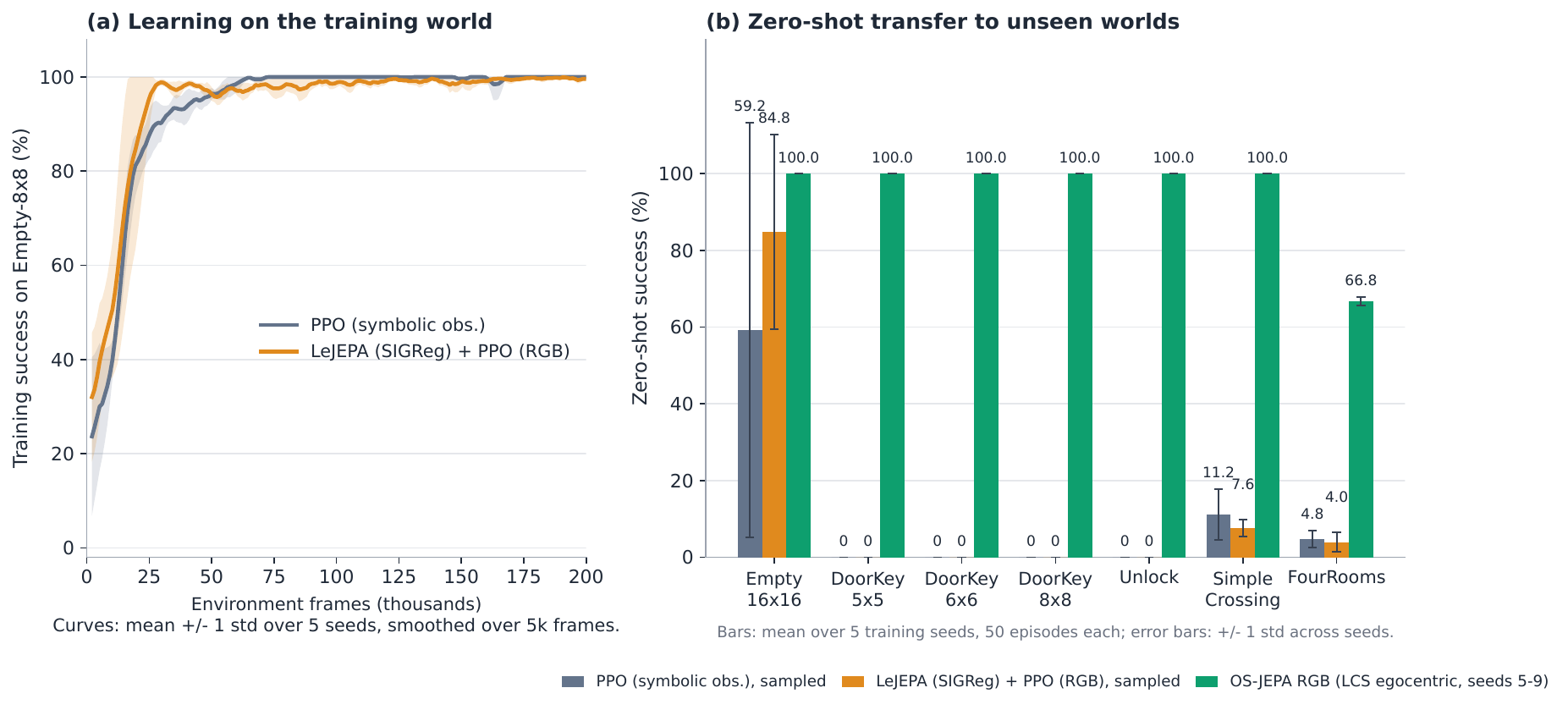}
  \caption{Training convergence versus zero-shot transfer from Empty-$8{\times}8$. Left:
  training success curves over 200{,}000 frames on Empty-$8{\times}8$ (development seeds 0--4,
  mean $\pm$ one standard deviation), where both PPO and LeJEPA (SIGReg) + PPO converge to
  99.6--100\%. Right: zero-shot transfer success (sampled mode for PPO baselines) across the
  benchmark worlds compared against the frozen OS-JEPA RGB reference agent (egocentric LCS
  without prior, prospective seeds 5--9).}
  \label{fig:transfer}
\end{figure}

PPO masters its training room in 11.0 steps but collapses to 0.0\% on every DoorKey and Unlock
task (Table~\ref{tab:reference}, Figure~\ref{fig:transfer}). Sampled evaluation reaches 59.2\%
on Empty-$16{\times}16$ (0.0\% greedy), 11.2\% on SimpleCrossing and 4.8\% on FourRooms,
barely above the random baseline (6.4\% and 3.2\%).

\paragraph{Adding a frozen LeJEPA-inspired RGB encoder before PPO.}
To test whether modern JEPA-style representation learning alone unlocks transfer for a monolithic
policy, we evaluate a local, action-conditioned adaptation of LeJEPA's SIGReg objective
\cite{balestriero2025lejepa}. The same RGBPatchEncoder (7{,}760 weights) is pretrained for
1{,}500 updates on 80 Empty-$8{\times}8$ RGB trajectories of up to 40 actions
(\texttt{highlight=False}), backpropagating through both consecutive-frame branches with neither
EMA nor stop-gradient. The loss combines next-latent squared prediction error with a SIGReg
Epps--Pulley characteristic-function penalty toward a standard Gaussian across 256 random
one-dimensional projections (weight $\lambda=0.05$, i.e., 0.95 prediction plus 0.05 SIGReg, where
$\lambda$ denotes the regularisation weight rather than the PPO advantage parameter). The encoder
is then frozen and paired with the same PPO ActorCritic architecture adapted to 16 latent
channels (192{,}296 trainable weights), trained for 200{,}000 requested Empty-$8{\times}8$
interactions (199{,}680 executed in full rollout blocks) with identical PPO hyperparameters.

Every seed reaches 100\% training success in its final 50-episode window
(Figure~\ref{fig:transfer}, left). At test time, however, Empty-$8{\times}8$ reaches 20.0\%
greedy versus 100.0\% sampled. Sampled transfer improves over symbolic PPO on
Empty-$16{\times}16$ (84.8\% versus 59.2\%), yet drops to 14.0\% on Empty-$5{\times}5$, 7.6\%
on SimpleCrossing (0.4\% greedy) and 4.0\% on FourRooms (2.0\% greedy), while every DoorKey
and Unlock task remains at 0.0\% in both modes (Table~\ref{tab:reference}). Thus, placing a
frozen predictive RGB encoder in front of a monolithic PPO policy does not reproduce the
zero-shot transfer achieved by our modular decomposition.

Several caveats bound this comparison. We evaluated only the frozen-encoder regime (without joint
fine-tuning or raw-pixel end-to-end PPO), and logged final pretraining effective ranks are 2.1 to
2.8 out of 16 on training tile minibatches (computed via singular-value entropy rather than the
covariance-eigenvalue metric used elsewhere in the benchmark). More broadly, budgets and priors
are not matched: OS-JEPA uses at most 4{,}000 reward-free world-model interactions (3{,}200 RGB)
and 18{,}000 intrinsically rewarded System~1 interactions plus calibration, alongside engineered
graph, geometric and interaction routines, whereas PPO learns end-to-end from sparse reward
without transfer-specific tuning. Note also that only 7{,}760 of the 60{,}680 RGB world-model
weights are active during control, excluding the non-neural graph and perception routines.

\section{Discussion, limitations and outlook}
\label{sec:discussion}

Our results separate three distinct findings. First, a gated local residual architecture supports
compact latent dynamics prediction and outperforms an untuned Transformer at a fixed low-data
budget. Second, automatically learned egocentric classifier rules yield a tiny, inspectable motor
policy of 27 to 35 rules. Third, pairing those frozen reflexes with an episodic subgoal graph and
generic interaction enables zero-shot transfer across unseen rooms, keys and locked doors. Crucially,
the reference controller relies on inverse-dynamics perception rather than forward latent
predictions, and because the encoder is frozen before predictor training, forward modelling has
no indirect effect on control. Meanwhile, LeJEPA (SIGReg) + PPO improves sampled scaling on
Empty-$16{\times}16$ but remains at 0.0\% on DoorKey and Unlock, reinforcing that modular
decomposition rather than pretrained predictive features alone drives transfer in this setting.

\paragraph{Limitations.}
\begin{itemize}
 \item \textbf{Full-grid, controlled rendering.} Both modalities observe the full top-down grid,
       and RGB disables the rotating field-of-view highlight (\texttt{highlight=False}), which
       disrupted an earlier pixel variant. Natural images, partial observability and rendering
       invariance remain untested.
 \item \textbf{Residual failures and exploration.} FourRooms remains at 64.0\% symbolic and
       66.8\% RGB on fresh seeds, and one development RGB seed solves only 27 of 50
       DoorKey-$5{\times}5$ episodes. In a post hoc diagnostic with the same frozen agents and the same 50
       test layouts, changing only the step limit from 100 to 200 and 400 steps raised FourRooms
       success to 100.0\% and 100.0\% (symbolic) and to 96.8\% and 100.0\% (RGB). Every failure
       under the native limit ended while the agent was still discovering new cells, and none
       followed a short periodic cycle, so the residual failures are exploration-bound rather than
       reflex failures. Exploration remains inefficient, however: recovered episodes needed 137.8
       (symbolic) and 154.4 (RGB) steps on average, against mean oracle shortest paths of 22.8 and
       23.0 steps, which motivates more principled exploration, for instance MDP-based planning
       over the episodic graph.
 \item \textbf{Risky worlds.} In a post hoc zero-shot test on LavaCrossingS9N1 and LavaGapS5
       with the same frozen agents (training seeds 5 to 9, 50 test layouts), the reference agent
       never succeeds in a symbolic episode, with or without the one-step predictor prior (without the prior, every LavaGapS5 episode and 99.2\% of LavaCrossingS9N1 episodes end in lava, the rest time out),
       although lava appears among the salient targets at reset in every symbolic layout. RGB
       success stays between 2.4\% and 19.2\%, with high variance across seeds. A world model
       trained only in safe rooms does not protect the agent from a hazard it never experienced;
       learning risk from experience is left to future work.
 \item \textbf{Engineered structure.} Grid coordinates, four calibrated orientations, adjacent
       subgoals, rarity thresholds, frontier weights, generic interaction actions and
       anti-oscillation are engineered priors within which System~1 rules are learned. The
       softly localised egocentric comparison does not isolate coordinate frame alone.
 \item \textbf{Statistical and comparative scope.} Fresh training seeds share the 50 test
       layouts with development, Empty layouts repeat, and identical deterministic traces
       preclude treating pooled episodes as independent trials. The fixed-budget predictor
       comparison uses three MPS seeds and an untuned Transformer. Both PPO baselines use a
       single untuned setting with symbolic PPO on one-hot grids and LeJEPA + PPO restricted to
       a frozen encoder; budget-matched comparisons, joint fine-tuning, target-task PPO and
       model-based agents such as DreamerV3 \cite{hafner2025mastering} remain to be evaluated.
 \item \textbf{Prediction and representation scope.} Global five-step prediction degrades below
       persistence on unseen FourRooms structure despite accurate changing-cell ratios. Latent
       representations exhibit low effective rank (Appendix~\ref{app:cost}), and the predictor
       has no demonstrated control benefit in the reference system.
\end{itemize}

\paragraph{Outlook and open directions.}
In a safe, closed-loop observable environment where bumping into a wall carries no irreversible
penalty, frozen reflexes paired with an episodic graph are sufficient and render forward latent
prediction superfluous at control time. By contrast, in risky environments where unsafe contact
is costly or irreversible (such as lava, cliffs or physical robots), or when planning and learning
must rely on imagined rollouts, forward latent prediction regains a central role. A natural next
question is therefore how to couple our compact gated local predictor with safety-critical or
imagination-based control. Extending the framework to continuous control
will require temporal or proprioceptive inputs, continuous-action policies and rigorous checks
against zero-action baselines, as exploratory continuous-control attempts remain unvalidated.
Coordinate-free latent graphs, adaptive consolidation, rendering robustness under
\texttt{highlight=True} and a broader controlled extension of the predictor comparison likewise
remain open research directions; archived prototypes are retained in the repository for
transparency.

\section{Conclusion}
\label{sec:conclusion}

We have shown that a compact patch encoder and gated local predictor learn accurate local latent
dynamics on MiniGrid, outperforming an untuned Transformer in a fixed-budget comparison, while
frozen, automatically learned ACS2-ego reflexes paired with episodic subgoals and generic
interaction achieve zero-shot transfer from a single empty room. On five fresh training seeds,
the reference controller solves 100.0\% of test episodes across eight tasks in both symbolic
and RGB modalities, and reaches 64.0\% (symbolic) and 66.8\% (RGB) on FourRooms, whereas PPO
and LeJEPA (SIGReg) + PPO remain at 0.0\% on all DoorKey and Unlock tasks. Because the
reference controller invokes the encoder but never the predictor, the central lesson is clear:
compact latent prediction and zero-shot control utility should be evaluated separately, and
tiny, inspectable frozen reflexes can generalise remarkably far when episodic planning supplies
their subgoals.

\section*{Reproducibility statement}
All reported measurements derive from archived logs and generated tables. The repository,
\url{https://github.com/osagit/OS-JEPA}, provides the source code, episode records and asset
generators. Appendix~\ref{app:repro} maps every experiment in this paper to its exact scripts
and log directories, separating deterministic benchmark campaigns from exploratory MPS runs.

\bibliographystyle{plainnat}
\bibliography{references}

\clearpage
\appendix

\section{Initial configuration and its module ablations}
\label{app:initial}

The first E13 configuration used allocentric ACS2 with a predictor-derived obstacle prior. It
was fixed before the subsequent ablations and evaluated on development seeds 0--4. It is retained
here to document selection of the reference agent, not as a second reference result.

\paragraph{Allocentric state and training difference.}
Let $\pi=(i,j)$ and $d$ be the hard self-position and orientation read from the closest latent
self-prototype, and let $\pi^g=(i^g,j^g)$ be the subgoal position. The initial state was
\begin{equation}
 \sigma_{\rm allo}=
 \big(d,\operatorname{sgn}(i^g-i),\operatorname{sgn}(j^g-j)\big),
\end{equation}
where $\operatorname{sgn}$ returns $-1$, $0$ or $1$ according to the sign of its argument.
Symbolic initial training selected arbitrary interior subgoals, omitted the $-0.02$ step penalty
and stopped bootstrapping on subgoal or environment termination. Initial RGB training already
used adjacent subgoals, the step penalty and subgoal-terminal bootstrapping. Thus the symbolic
allocentric/egocentric contrast changes both state and recipe, whereas RGB holds these recipe
choices fixed. RGB still changes hard versus soft pose extraction and the random training stream,
so neither comparison is a strict frame-only experiment.

\paragraph{One-step predictor prior.}
Before acting, the initial agent predicts a \textsc{forward} action. If the predicted self-position
does not move, it adds the front cell to a predicted-blocked set $P$. The frontier score then adds
$20\mathbb{1}[f\in P]$ to Equation~\ref{eq:frontier}, where $\mathbb{1}$ denotes an indicator
(equal to one when its condition holds, zero otherwise). The reference has no such set or penalty
and never calls the predictor. Observed failed moves still update the blocked set $B$.

\begin{table}[t]
 \centering
 \caption{Initial symbolic configuration: mean $\pm$ standard deviation over five training seeds,
 50 test episodes each. Intervals are descriptive pooled Wilson intervals, except $^\dagger$Empty
 (one test layout, interval over training seeds). Steps condition on success.}
 \label{tab:main}
 \resizebox{\linewidth}{!}{\begin{tabular}{lrrcccc}
\toprule
Environment & max steps & layouts & Success (\%) & 95\% CI & Steps (succ.) & Random (\%) \\
\midrule
Empty 5x5 & 100 & 1 & 100.0 $\pm$ 0.0 & [56.6, 100.0]$^\dagger$ & 5.8 $\pm$ 1.1 & 42.0 $\pm$ 6.2 \\
Empty 8x8 & 256 & 1 & 100.0 $\pm$ 0.0 & [56.6, 100.0]$^\dagger$ & 11.8 $\pm$ 1.1 & 24.0 $\pm$ 9.3 \\
Empty 16x16 & 1024 & 1 & 100.0 $\pm$ 0.0 & [56.6, 100.0]$^\dagger$ & 27.8 $\pm$ 1.1 & 11.2 $\pm$ 5.9 \\
DoorKey 5x5 & 250 & 31 & 100.0 $\pm$ 0.0 & [98.5, 100.0] & 30.1 $\pm$ 12.5 & 8.4 $\pm$ 3.8 \\
DoorKey 6x6 & 360 & 48 & 100.0 $\pm$ 0.0 & [98.5, 100.0] & 38.7 $\pm$ 17.1 & 7.2 $\pm$ 3.3 \\
DoorKey 8x8 & 640 & 50 & 100.0 $\pm$ 0.0 & [98.5, 100.0] & 70.8 $\pm$ 44.4 & 2.8 $\pm$ 3.9 \\
Unlock & 288 & 50 & 98.0 $\pm$ 4.5 & [95.4, 99.1] & 25.8 $\pm$ 10.4 & 5.2 $\pm$ 5.0 \\
SimpleCrossing S9N1 & 324 & 27 & 100.0 $\pm$ 0.0 & [98.5, 100.0] & 64.9 $\pm$ 28.3 & 6.4 $\pm$ 4.8 \\
Four Rooms & 100 & 50 & 63.2 $\pm$ 9.4 & [57.1, 68.9] & 26.7 $\pm$ 5.2 & 3.2 $\pm$ 3.0 \\
\bottomrule
\end{tabular}
}
\end{table}

The initial agent succeeds in 245 of 250 Unlock episodes and 158 of 250 FourRooms episodes,
with 100\% success elsewhere (Table~\ref{tab:main}). Its successful path lengths relative to
the oracle are 1.03 to 1.16 on Empty, 1.71 on FourRooms and 4.48 on SimpleCrossing. These are
\emph{initial-configuration} path-efficiency measurements, not reference-controller costs.

\begin{table}[t]
 \centering
 \caption{Module ablations of the initial symbolic configuration, not the final reference agent.
 Success (\%), mean $\pm$ standard deviation over five training seeds.}
 \label{tab:ablation}
 \small
 \begin{tabular}{lccccc}
\toprule
Environment & Random & S1 only & S1+blocked & Full w/o inter. & Full \\
\midrule
Empty 5x5 & 42.0 $\pm$ 6.2 & 100.0 $\pm$ 0.0 & 20.0 $\pm$ 44.7 & 100.0 $\pm$ 0.0 & 100.0 $\pm$ 0.0 \\
Empty 8x8 & 24.0 $\pm$ 9.3 & 100.0 $\pm$ 0.0 & 20.0 $\pm$ 44.7 & 100.0 $\pm$ 0.0 & 100.0 $\pm$ 0.0 \\
Empty 16x16 & 11.2 $\pm$ 5.9 & 100.0 $\pm$ 0.0 & 20.0 $\pm$ 44.7 & 100.0 $\pm$ 0.0 & 100.0 $\pm$ 0.0 \\
DoorKey 5x5 & 8.4 $\pm$ 3.8 & 0.0 $\pm$ 0.0 & 0.0 $\pm$ 0.0 & 0.0 $\pm$ 0.0 & 100.0 $\pm$ 0.0 \\
DoorKey 6x6 & 7.2 $\pm$ 3.3 & 0.0 $\pm$ 0.0 & 0.0 $\pm$ 0.0 & 0.0 $\pm$ 0.0 & 100.0 $\pm$ 0.0 \\
DoorKey 8x8 & 2.8 $\pm$ 3.9 & 0.0 $\pm$ 0.0 & 0.0 $\pm$ 0.0 & 0.0 $\pm$ 0.0 & 100.0 $\pm$ 0.0 \\
Unlock & 5.2 $\pm$ 5.0 & 0.0 $\pm$ 0.0 & 0.0 $\pm$ 0.0 & 0.0 $\pm$ 0.0 & 98.0 $\pm$ 4.5 \\
SimpleCrossing S9N1 & 6.4 $\pm$ 4.8 & 6.0 $\pm$ 0.0 & 2.0 $\pm$ 4.5 & 100.0 $\pm$ 0.0 & 100.0 $\pm$ 0.0 \\
Four Rooms & 3.2 $\pm$ 3.0 & 37.2 $\pm$ 1.1 & 10.8 $\pm$ 10.5 & 63.2 $\pm$ 9.4 & 63.2 $\pm$ 9.4 \\
\bottomrule
\end{tabular}

\end{table}

\emph{S1 only} aims the frozen allocentric rules directly at the most salient cell.
\emph{Full w/o interaction} removes the generic interaction primitive.
\emph{S1+blocked} is an older variant trained for 150 episodes in Empty-$5{\times}5$ with
an additional predicted-blocked bit and environment reward. A replay-based predictor update,
inspired by AdaJEPA \cite{wang2026adajepa}, improves wall detection but not reliable control:
only one of five seeds succeeds on Empty. An archived rerun improves FourRooms wall detection
from 21.7\% to 100\% but does not reproduce an earlier single-run empty-room success. This
variant is not part of the frozen reference architecture.

\begin{table}[t]
 \centering
 \caption{Module ablations re-run on the final reference agent (ACS2-ego without prior), with
 the frozen checkpoints of training seeds 5 to 9. Success (\%), mean $\pm$ standard deviation
 over the five seeds (shown only when nonzero), symbolic / RGB. Random ignores observations.
 The re-run reference matches the saved results in all 2{,}250 episodes per modality.}
 \label{tab:ablationref}
 \small
 \resizebox{\linewidth}{!}{\begin{tabular}{lcccc}
\toprule
Environment & Random & S1 only & Full w/o inter. & Full (reference) \\
\midrule
Empty 5x5 & 44.0 $\pm$ 5.8 & 100.0 / 100.0 & 100.0 / 100.0 & 100.0 / 100.0 \\
Empty 8x8 & 20.4 $\pm$ 6.1 & 100.0 / 100.0 & 100.0 / 100.0 & 100.0 / 100.0 \\
Empty 16x16 & 14.0 $\pm$ 5.1 & 100.0 / 100.0 & 100.0 / 100.0 & 100.0 / 100.0 \\
DoorKey 5x5 & 5.2 $\pm$ 4.1 & 0.0 / 0.0 & 0.0 / 0.0 & 100.0 / 100.0 \\
DoorKey 6x6 & 4.0 $\pm$ 3.7 & 0.0 / 0.0 & 0.0 / 0.0 & 100.0 / 100.0 \\
DoorKey 8x8 & 1.2 $\pm$ 1.8 & 0.0 / 0.0 & 0.0 / 0.0 & 100.0 / 100.0 \\
Unlock & 6.0 $\pm$ 3.7 & 0.0 / 0.0 & 0.0 / 0.0 & 100.0 / 100.0 \\
SimpleCrossing S9N1 & 5.6 $\pm$ 2.2 & 6.0 / 4.4 $\pm$ 2.2 & 100.0 / 100.0 & 100.0 / 100.0 \\
Four Rooms & 4.0 $\pm$ 2.4 & 36.0 / 34.8 $\pm$ 1.1 & 64.0 / 66.8 $\pm$ 1.1 & 64.0 / 66.8 $\pm$ 1.1 \\
\bottomrule
\end{tabular}
}
\end{table}

On the final reference, \emph{S1 only} aims the frozen egocentric rules directly at the most
salient cell, with no episodic graph and no interaction primitive.

\begin{table}[t]
 \centering
 \caption{Development ablations: success (\%), with mean successful-episode length in parentheses.
 ACS2 without further qualifier is allocentric; ACS2 ego and XCSR use egocentric inputs.
 Unmarked ego columns retain the prior; ``no prior'' removes it. ``='' reuses the same rules as
 the preceding controller column. These contrasts led to selection of the reference.}
 \label{tab:abl2}
 \resizebox{\linewidth}{!}{\begin{tabular}{lccccccccc}
\toprule
& \multicolumn{5}{c}{Symbolic grid} & \multicolumn{4}{c}{RGB pixels} \\
\cmidrule(lr){2-6}\cmidrule(lr){7-10}
Environment & ACS2 & \makecell{ACS2\\no prior} & \makecell{ACS2\\ego} & XCSR & \makecell{XCSR\\no prior} & ACS2 & \makecell{ACS2\\ego} & XCSR & \makecell{XCSR\\no prior} \\
\midrule
Empty 5x5 & 100.0 (5.8) & 100.0 (5.8) & 100.0 (5.0) & 100.0 (5.0) & 100.0 (5.0) & 60.0 (5.0) & 100.0 (5.0) & 100.0 (5.0) & 100.0 (5.0) \\
Empty 8x8 & 100.0 (11.8) & 100.0 (11.8) & 100.0 (11.0) & 100.0 (11.0) & 100.0 (11.0) & 60.0 (11.0) & 100.0 (11.0) & 100.0 (11.0) & 100.0 (11.0) \\
Empty 16x16 & 100.0 (27.8) & 100.0 (27.8) & 100.0 (27.0) & 100.0 (27.0) & 100.0 (27.0) & 60.0 (27.0) & 100.0 (27.0) & 100.0 (27.0) & 100.0 (27.0) \\
DoorKey 5x5 & 100.0 (30.1) & 100.0 (16.6) & 100.0 (27.0) & 100.0 (26.9) & 100.0 (15.0) & 60.0 (28.6) & 90.8 (26.8) & 90.8 (26.8) & 90.8 (14.2) \\
DoorKey 6x6 & 100.0 (38.7) & 100.0 (19.2) & 100.0 (35.0) & 100.0 (35.1) & 100.0 (17.7) & 60.0 (29.9) & 100.0 (32.2) & 100.0 (32.0) & 100.0 (17.4) \\
DoorKey 8x8 & 100.0 (70.8) & 100.0 (25.4) & 100.0 (63.5) & 100.0 (62.9) & 100.0 (24.0) & 60.0 (44.2) & 100.0 (49.7) & 100.0 (49.6) & 100.0 (23.7) \\
Unlock & 98.0 (25.8) & 98.0 (14.8) & 98.0 (24.7) & 98.0 (24.1) & 98.0 (14.2) & 65.6 (15.1) & 100.0 (18.7) & 100.0 (18.5) & 100.0 (14.1) \\
SimpleCrossing S9N1 & 100.0 (64.9) & 100.0 (47.8) & 100.0 (56.8) & 100.0 (57.1) & 100.0 (41.8) & 60.0 (93.2) & 100.0 (90.9) & 100.0 (90.8) & 100.0 (43.8) \\
Four Rooms & 63.2 (26.7) & 66.8 (26.3) & 64.0 (26.0) & 63.6 (26.2) & 67.6 (25.5) & 36.8 (18.5) & 51.2 (23.2) & 49.2 (19.9) & 67.2 (25.6) \\
\midrule
S1 rules & 111--114 & = & 29--31 & 45--60 & = & 110--118 & 29--35 & 39--59 & = \\
Sanity 16/16 & 5/5 & = & 5/5 & 5/5 & = & 3/5 & 5/5 & 5/5 & = \\
\bottomrule
\end{tabular}
}
\end{table}

Table~\ref{tab:abl2} records the development contrasts. For example, initial symbolic
DoorKey-$8{\times}8$ falls from 70.8 to 25.4 successful-episode steps without the prior. XCSR
falls from 62.9 to 24.0. These reductions are not a universal multiplicative effect, and do not
license transferring an allocentric diagnostic to every controller or modality.

\section{RGB development failures and the post hoc diagnostic}
\label{app:rgb}

\begin{table}[t]
 \centering
 \caption{Initial configuration on symbols and RGB, five seeds. The S1 gate ($^\ddagger$) is a
 post hoc diagnostic: retrain on other Empty-Random-$5{\times}5$ training episodes until the
 neighbour check passes, only for the two failing seeds. It is not the reference training rule.}
 \label{tab:rgb}
 \small
 \begin{tabular}{lccccc}
\toprule
Environment & Symbolic & RGB & RGB + S1 gate$^\ddagger$ & RGB w/o inter. & RGB S1 only \\
\midrule
Empty 5x5 & 100.0 $\pm$ 0.0 & 60.0 $\pm$ 54.8 & 100.0 $\pm$ 0.0 & 60.0 $\pm$ 54.8 & 100.0 $\pm$ 0.0 \\
Empty 8x8 & 100.0 $\pm$ 0.0 & 60.0 $\pm$ 54.8 & 100.0 $\pm$ 0.0 & 60.0 $\pm$ 54.8 & 100.0 $\pm$ 0.0 \\
Empty 16x16 & 100.0 $\pm$ 0.0 & 60.0 $\pm$ 54.8 & 100.0 $\pm$ 0.0 & 60.0 $\pm$ 54.8 & 100.0 $\pm$ 0.0 \\
DoorKey 5x5 & 100.0 $\pm$ 0.0 & 60.0 $\pm$ 54.8 & 90.8 $\pm$ 20.6 & 0.0 $\pm$ 0.0 & 0.0 $\pm$ 0.0 \\
DoorKey 6x6 & 100.0 $\pm$ 0.0 & 60.0 $\pm$ 54.8 & 100.0 $\pm$ 0.0 & 0.0 $\pm$ 0.0 & 0.0 $\pm$ 0.0 \\
DoorKey 8x8 & 100.0 $\pm$ 0.0 & 60.0 $\pm$ 54.8 & 100.0 $\pm$ 0.0 & 0.0 $\pm$ 0.0 & 0.0 $\pm$ 0.0 \\
Unlock & 98.0 $\pm$ 4.5 & 65.6 $\pm$ 48.1 & 100.0 $\pm$ 0.0 & 0.0 $\pm$ 0.0 & 0.0 $\pm$ 0.0 \\
SimpleCrossing S9N1 & 100.0 $\pm$ 0.0 & 60.0 $\pm$ 54.8 & 100.0 $\pm$ 0.0 & 60.0 $\pm$ 54.8 & 6.8 $\pm$ 1.8 \\
Four Rooms & 63.2 $\pm$ 9.4 & 36.8 $\pm$ 21.9 & 49.2 $\pm$ 16.0 & 36.8 $\pm$ 21.9 & 30.8 $\pm$ 8.2 \\
\bottomrule
\end{tabular}

\end{table}

Two of five initial RGB seeds fail one of 16 neighbour checks: for one orientation a subgoal
straight ahead produces a turn rather than \textsc{forward}. They loop despite a predictor that
beats persistence. Retraining only System~1 on other training episodes until the check passes
(two attempts for one seed, three for the other) recovers performance on most tasks, but leaves
DoorKey-$5{\times}5$ at 90.8\% and FourRooms at 49.2\%. The criterion was chosen after seeing
the failure and is diagnostic, not prospective evidence. No test episode was used as training data.
The final reference instead uses ACS2-ego without conditional retraining and was confirmed on
fresh training seeds.

Earlier three-seed RGB experiments used MPS and are exploratory predecessors, not additional
independent E13 confirmation. The archived rerun reports seven tasks at 100\%, SimpleCrossing
85.0\% and FourRooms 51.7\%; the researcher's earlier unarchived numerical report is not used as
a paper result. The preserved rerun log is listed in Appendix~\ref{app:repro}.

\section{Classifier updates and the continuous-input variant}
\label{app:s1updates}

\paragraph{Reduced ACS2.}
A classifier is $(c,a,e,q,\kappa)$, where $c$ is an exact input condition, $a$ an action,
$e$ the anticipated state change, $q$ its return estimate and $\kappa\in[0,1]$ its anticipation
quality. For current state $\sigma$, the match set $M(\sigma)$ contains classifiers with
$c=\sigma$. After action $a$ produces next state $\sigma'$ and reward $r$, matching rules with
that action update
\begin{equation}
 q\leftarrow q+\alpha\big(r+\gamma\max_{M(\sigma')}q-q\big),
 \qquad \alpha=0.25,\quad\gamma=0.95.
\end{equation}
The next-state maximum is zero on a terminal subgoal or an empty match set. The quality increases
by 0.1, capped at 1, for a correct anticipated effect, and decreases by 0.1, floored at 0,
otherwise. If no rule anticipates the observed effect, a new exact rule is created. There is no
genetic algorithm, wildcard generalisation or hand-written reflex population.

On symbolic inputs, greedy action selection maximises $q(1+\kappa)/2$; on RGB it maximises
$q$ alone. The 16-state check considers four headings and four adjacent subgoals: aligned states
must select \textsc{forward}, nonaligned states a rotation. It is a local action check, not an
end-to-end navigation guarantee. The allocentric check directly supplies discrete states; the
egocentric check constructs latent observations and passes them through the feature extractor.

\paragraph{Continuous-input XCSR.}
XCSR uses the vector
\begin{equation}
 x=\big[u\cdot h,\ u\cdot h^\perp,\ \min(\|\delta\|_2,2)/2\big]
 \in[-1,1]^2\times[0,1],
\end{equation}
with $u,h,\delta$ defined in Section~\ref{sec:s1}. Its third component is clipped distance.
Each rule covers a box $[\ell,\upsilon]\subset\mathbb{R}^3$, with lower and upper bounds
$\ell,\upsilon$, and predicts a return $p$ for one discrete action. It also stores prediction
error $\varepsilon$ and fitness $F$. For action $a$, the prediction array
$\operatorname{PA}(x,a)$ is the fitness-weighted average of matching predictions. Selection
maximises this array; a covering rule is created when an action lacks a match during training.

The return target is $R=r+\gamma\max_a\operatorname{PA}(x',a)$, where $x'$ is the next
input, $r$ the intrinsic reward and $\gamma=0.95$; the future term vanishes at subgoal completion.
With $p_{\rm old}$ the pre-update prediction, the action-set rules update
\begin{equation}
 p\leftarrow p+\beta'(R-p),\qquad
 \varepsilon\leftarrow\varepsilon+\beta'(|R-p_{\rm old}|-\varepsilon),\qquad
 F\leftarrow F+\beta\left(\frac{k}{\sum k}-F\right).
\end{equation}
Here $\beta=0.2$, $\beta'=1/n$ for rule experience $n<1/\beta$ and $\beta$ otherwise.
The accuracy is $k=1$ below error threshold $\varepsilon_0=0.05$ and
$k=\alpha_{\rm acc}(\varepsilon/\varepsilon_0)^{-\nu}$ otherwise, with
$\alpha_{\rm acc}=0.1$ and $\nu=5$; the sum runs over the action set. Covering half-widths are
uniform in $[0.15,0.45]$, low-fitness rules are pruned under a 200-rule cap, and there is no
genetic algorithm. Training uses the adjacent-subgoal recipe of Section~\ref{sec:s1}.

Hyperparameters were selected in the earlier prototype on seeds 42, 123, 7, 99 and 2026, not
retuned on deterministic development seeds. On seeds 0--4, XCSR uses 45--60 rules symbolically
and 39--59 on RGB; on fresh seeds it uses 45--55 and 48--57, respectively. Its smaller population
relative to \emph{allocentric} ACS2 is not an advantage over ACS2-ego. These experiments test
continuous inputs to discrete actions, not continuous motor control.

\section{Training losses and modality-specific details}
\label{app:training}

\paragraph{Symbolic encoder.}
Phase~1 uses 100 random-walk episodes of at most 40 steps in Empty-$8{\times}8$, then 250 Adam
updates with batch 64 and learning rate $2\cdot10^{-3}$. Its objective is
\begin{equation}
 \mathcal{L}_1=\operatorname{CE}(I(z_t,z_{t+1}),a_t)
                 +0.1\mathcal{L}_{\rm var}+0.02\mathcal{L}_{\rm cov}.
\end{equation}
$I$ is an inverse-dynamics head: a $3{\times}3$ convolution on
$[z_t;z_{t+1};z_{t+1}-z_t]$, spatial max-pooling and a linear action classifier.
$\operatorname{CE}$ denotes cross-entropy. Treating every cell in the batch as a latent sample,
let $s_c$ be the standard deviation of channel $c$ and $\Sigma$ its channel covariance matrix.
The VICReg terms are
\begin{equation}
 \mathcal{L}_{\rm var}=\frac1C\sum_{c=1}^C\max(0,1-s_c),\qquad
 \mathcal{L}_{\rm cov}=\frac1C\sum_{c\ne c'}\Sigma_{cc'}^2,
 \qquad s_c=\sqrt{\operatorname{Var}(z_c)+10^{-4}}.
\end{equation}
Indices $c,c'$ label latent channels; $\operatorname{Var}$ is variance over batch cells.

\paragraph{Symbolic predictor.}
The encoder is frozen. The predictor has an action embedding of dimension $C$, two hidden
$3{\times}3$ convolutions and a $3{\times}3$ head that emits gate and update. The head weights
and biases start at zero, making the initial output exactly persistence. Phase~2 uses 400 Adam
updates, learning rate $10^{-3}$, batch 64, with rollout horizon $K=5$:
\begin{equation}
 \mathcal{L}_2=\frac1K\sum_{k=1}^K
 \operatorname{mean}\big(w_k\odot(\hat z_{t+k}-z_{t+k})^2\big),\qquad
 w_k=1+10\mathbb{1}[\|z_{t+k}-z_{t+k-1}\|_2>0.05].
\end{equation}
The norm is over channels per cell; the mean covers batch, channels and cells. The mask weights
changing cells 11 times as much as unchanged cells. Predictions unroll from $z_t$ on their own
outputs using the recorded actions. This loss mask compares consecutive targets, unlike the
initial-to-horizon changing-cell mask used for evaluation.

\paragraph{RGB encoder and predictor.}
RGB training uses 80 episodes of at most 40 steps and 250 encoder updates, with the same encoder
learning rate and batch size as the symbolic phase. The inverse-dynamics head pools features
weighted by $\|z_{t+1}[:,i,j]-z_t[:,i,j]\|_2$, rather than unweighted spatial pooling, to focus on
moving tiles. A local isometry objective matches root-mean-square latent distances to twice the
corresponding pixel distances: it uses random tile pairs and temporal pairs of tiles that change.
The encoder objective adds inverse-dynamics cross-entropy, this isometry loss and
$0.01\operatorname{mean}(z_t^2)$, where the mean covers batch, channels and cells. RGB does not
use the symbolic VICReg objective.

The RGB predictor embeds actions in eight dimensions, uses two hidden $3{\times}3$ convolutions
and separate $1{\times}1$ gate/update heads, with gate bias initialised to $-2$. It does not start
exactly at persistence. Phase~2 runs for 600 Adam updates, learning rate $2\cdot10^{-3}$ and
batch 64, with a robust element-wise loss
\begin{equation}
 \ell_\beta(e)=\beta\log\cosh(e/\beta),\qquad\beta=0.2,
\end{equation}
where $e$ is a scalar prediction error and $\beta$ its transition scale. The gradient is
$\tanh(e/\beta)$, bounded by one in magnitude. The objective averages over latent elements and
five rollout steps. It is quadratic near zero and linear in magnitude for large errors, without
being a bounded loss value.

The J17 Gated network uses this RGB predictor architecture, but receives symbolic latents and
trains with unweighted mean-squared error for 300 updates, learning rate $2\cdot10^{-3}$.
Its architecture, data modality and training recipe must therefore not be conflated. The
Transformer has learned absolute positions and a residual output, correcting an earlier project
comparison in which the identity path was missing.

\begin{table}[t]
 \centering
 \caption{RGB E13 world model: error/persistence, all cells / changing cells, means over five
 seeds. The model was trained only on Empty-$8{\times}8$.}
 \label{tab:wmrgb}
 \small
 \begin{tabular}{lccccc}
\toprule
Environment & t+1 & t+2 & t+3 & t+4 & t+5 \\
\midrule
Empty-8x8 (train) & 0.026 / 0.023 & 0.037 / 0.033 & 0.047 / 0.041 & 0.060 / 0.051 & 0.072 / 0.061 \\
Empty-16x16 & 0.015 / 0.013 & 0.022 / 0.018 & 0.027 / 0.023 & 0.035 / 0.028 & 0.041 / 0.032 \\
DoorKey-8x8 & 0.425 / 0.095 & 0.645 / 0.190 & 0.737 / 0.236 & 0.852 / 0.288 & 0.968 / 0.340 \\
FourRooms & 0.666 / 0.048 & 1.080 / 0.093 & 1.072 / 0.117 & 1.316 / 0.151 & 1.454 / 0.170 \\
\bottomrule
\end{tabular}

\end{table}

\section{Full prospective and reference records}
\label{app:prospective}

\begin{table}[t]
 \centering
 \caption{Prospective seeds 5--9, success (\%) and mean successful-episode length in parentheses.
 Criteria were fixed before execution. ACS2-ego without prior is the reference configuration;
 XCSR's 70.0\% symbolic FourRooms result is a separate variant.}
 \label{tab:prospective}
 \resizebox{\linewidth}{!}{\begin{tabular}{lcccccccc}
\toprule
& \multicolumn{4}{c}{Symbolic grid} & \multicolumn{4}{c}{RGB pixels} \\
\cmidrule(lr){2-5}\cmidrule(lr){6-9}
Environment & \makecell{ACS2-ego\\+ prior} & \makecell{ACS2-ego\\no prior} & \makecell{XCSR\\+ prior} & \makecell{XCSR\\no prior} & \makecell{ACS2-ego\\+ prior} & \makecell{ACS2-ego\\no prior} & \makecell{XCSR\\+ prior} & \makecell{XCSR\\no prior} \\
\midrule
Empty 5x5 & 100.0 (5.0) & 100.0 (5.0) & 100.0 (5.0) & 100.0 (5.0) & 100.0 (6.0) & 100.0 (5.0) & 100.0 (6.0) & 100.0 (5.0) \\
Empty 8x8 & 100.0 (11.0) & 100.0 (11.0) & 100.0 (11.0) & 100.0 (11.0) & 100.0 (11.0) & 100.0 (11.0) & 100.0 (11.0) & 100.0 (11.0) \\
Empty 16x16 & 100.0 (27.0) & 100.0 (27.0) & 100.0 (27.0) & 100.0 (27.0) & 100.0 (27.0) & 100.0 (27.0) & 100.0 (27.0) & 100.0 (27.0) \\
DoorKey 5x5 & 100.0 (26.4) & 100.0 (14.9) & 100.0 (26.7) & 100.0 (15.0) & 100.0 (21.8) & 100.0 (14.4) & 100.0 (21.8) & 100.0 (14.4) \\
DoorKey 6x6 & 100.0 (34.4) & 100.0 (17.7) & 100.0 (34.6) & 100.0 (17.8) & 100.0 (26.7) & 100.0 (17.4) & 100.0 (26.7) & 100.0 (17.4) \\
DoorKey 8x8 & 100.0 (57.1) & 100.0 (24.0) & 100.0 (57.2) & 100.0 (24.0) & 100.0 (42.5) & 100.0 (23.8) & 100.0 (42.4) & 100.0 (23.8) \\
Unlock & 100.0 (21.5) & 100.0 (14.1) & 100.0 (21.5) & 100.0 (14.2) & 100.0 (15.9) & 100.0 (14.1) & 100.0 (16.0) & 100.0 (14.2) \\
SimpleCrossing S9N1 & 100.0 (61.5) & 100.0 (40.8) & 100.0 (62.0) & 100.0 (42.5) & 100.0 (74.5) & 100.0 (43.2) & 100.0 (74.3) & 100.0 (43.2) \\
Four Rooms & 59.2 (23.5) & 64.0 (21.6) & 61.6 (26.6) & 70.0 (28.1) & 49.2 (20.1) & 66.8 (25.2) & 49.6 (19.3) & 66.8 (25.2) \\
\midrule
C1: S1 check 16/16 on 5/5 seeds &  & yes &  & yes &  & yes &  & yes \\
C2: $\geq$95\,\% on the 8 non-FourRooms worlds &  & yes &  & yes &  & yes &  & yes \\
C3: no prior $\leq$ steps, $\geq$ FourRooms &  & yes &  & yes &  & yes &  & yes \\
\bottomrule
\end{tabular}
}
\end{table}

\begin{table}[t]
 \centering
 \caption{Reference agent with descriptive Wilson intervals and successful-episode lengths.
 $^\dagger$Empty has one test layout; its interval uses training seeds. Other intervals pool
 repeated episodes across agents and should not be read as accounting for their dependence.}
 \label{tab:referencefull}
 \resizebox{\linewidth}{!}{\begin{tabular}{lccccc}
\toprule
& \multicolumn{2}{c}{Symbolic grid} & \multicolumn{2}{c}{RGB pixels} & \\
\cmidrule(lr){2-3}\cmidrule(lr){4-5}
Environment & seeds 0--4 & seeds 5--9 & seeds 0--4 & seeds 5--9 & Random \\
\midrule
Empty 5x5 & 100.0 [57, 100]$^\dagger$ (5.0) & 100.0 [57, 100]$^\dagger$ (5.0) & 100.0 [57, 100]$^\dagger$ (5.0) & 100.0 [57, 100]$^\dagger$ (5.0) & 42.0 \\
Empty 8x8 & 100.0 [57, 100]$^\dagger$ (11.0) & 100.0 [57, 100]$^\dagger$ (11.0) & 100.0 [57, 100]$^\dagger$ (11.0) & 100.0 [57, 100]$^\dagger$ (11.0) & 24.0 \\
Empty 16x16 & 100.0 [57, 100]$^\dagger$ (27.0) & 100.0 [57, 100]$^\dagger$ (27.0) & 100.0 [57, 100]$^\dagger$ (27.0) & 100.0 [57, 100]$^\dagger$ (27.0) & 11.2 \\
DoorKey 5x5 & 100.0 [98, 100] (15.0) & 100.0 [98, 100] (14.9) & 90.8 [87, 94] (14.2) & 100.0 [98, 100] (14.4) & 8.4 \\
DoorKey 6x6 & 100.0 [98, 100] (17.7) & 100.0 [98, 100] (17.7) & 100.0 [98, 100] (17.4) & 100.0 [98, 100] (17.4) & 7.2 \\
DoorKey 8x8 & 100.0 [98, 100] (24.0) & 100.0 [98, 100] (24.0) & 100.0 [98, 100] (23.8) & 100.0 [98, 100] (23.8) & 2.8 \\
Unlock & 98.0 [95, 99] (14.2) & 100.0 [98, 100] (14.1) & 100.0 [98, 100] (14.2) & 100.0 [98, 100] (14.1) & 5.2 \\
SimpleCrossing S9N1 & 100.0 [98, 100] (41.8) & 100.0 [98, 100] (40.8) & 100.0 [98, 100] (43.2) & 100.0 [98, 100] (43.2) & 6.4 \\
Four Rooms & 67.6 [62, 73] (25.5) & 64.0 [58, 70] (21.6) & 66.8 [61, 72] (25.2) & 66.8 [61, 72] (25.2) & 3.2 \\
\midrule
S1 rules (min--max) & 29--31 & 27--31 & 29--35 & 30--35 & -- \\
S1 check 16/16 & 5/5 & 5/5 & 5/5 & 5/5 & -- \\
\bottomrule
\end{tabular}
}
\end{table}

The selected configurations were committed for confirmation before the prospective campaigns
(commit \texttt{2654fbb}). The logs record unchanged code and hyperparameters. Fresh seeds
alter the learned models and rules, not the environment test-seed list. C1 concerns the local
System~1 action check; C2 task success; C3 lengths on two tasks and FourRooms success. None
requires success on entirely new test layouts, matched-budget superiority to PPO, or a control
benefit from the predictor. The development exceptions remain part of the evidence even though
all fresh seeds satisfy the criteria.

\section{Representation rank and historical costs}
\label{app:cost}

Effective rank is the exponential of the entropy of normalised latent-covariance eigenvalues;
it equals the channel count when all channels carry the same variance. In archived runs it ranges
from 1.24 to 1.82 out of 16 for symbolic E13 and from 1.5 to 1.8 for the duel; RGB has
$1.54\pm0.05$. Symbolic per-dimension standard deviation is about 0.45; RGB ranges from 0.29
to 0.36. The symbolic value remains below the VICReg target of one. Inverse-dynamics accuracy
nevertheless reaches 100\%, and the perception routines are usable in this setting. Whether this
is useful compression or partial collapse harmful to richer inputs remains unresolved.

The initial symbolic configuration takes $78.9\pm0.3$ seconds for world-model learning and
$1.13\pm0.16$ seconds for System~1 on an Apple M1 Pro CPU with two threads, yielding
$113\pm1.2$ rules. These are archived initial-configuration measurements, not timing claims for
the final ACS2-ego controller, whose population is 27 to 35 rules. Wall-clock costs depend on
machine load and implementation. The model counts exclude temporary inverse-dynamics training
heads; control additionally requires prototypes, a rule population, an episodic graph and
hand-designed routines. Parameter counts alone are not end-to-end memory or latency comparisons.

\section{Reproducibility and source map}
\label{app:repro}

{\raggedright
All numerical measurements are read from archived logs. Tables and figures are regenerated by
\path{scripts/generate_paper_assets.py}; the tables included here preserve their generated values.
The exact episode records, not rounded table entries, are the source for further analysis.\par
\emph{Deterministic E13 campaigns}, CPU, two threads per run:
\path{experiments/E13_benchmark_reproductible/run_benchmark.py} produces symbolic and RGB
initial results, the post hoc System~1 diagnostic, XCSR comparisons and the prior/representation
ablations on seeds 0--4. Reference development records are in
\path{artifacts/logs/E13_reference_dev/} and \path{artifacts/logs/E13_rgb_reference_dev/}; fresh
seeds 5--9 are in \path{artifacts/logs/E13_prospective/} and
\path{artifacts/logs/E13_rgb_prospective/}. The prospective Markdown table combines both
modalities under the symbolic campaign directory. The prior diagnostic is
\path{artifacts/logs/E13_ablations/diag_pred_prior.log}; it is analysis of initial symbolic
models, not a controller input.\par
\emph{PPO}:
\path{experiments/E13_benchmark_reproductible/ppo_baseline.py}, seeds 0--4, logs in
\path{artifacts/logs/E13_ppo/}. Training uses eight parallel environments, generalised advantage
estimation with parameter $\lambda=0.95$, clipping ratio 0.2 and entropy coefficient 0.01.
Both sampled and greedy policies are evaluated. The random baseline samples uniformly over the
seven MiniGrid actions. \path{oracle_shortest_paths.py} supplies privileged analysis only.\par
\emph{LeJEPA (SIGReg) + PPO}: \path{experiments/E13_lejepa_baseline/eval_lejepa_ppo.py}, seeds 0--4,
50 test episodes, records under \path{artifacts/logs/E13_lejepa_baseline/}. Pretraining uses AdamW
at $10^{-3}$, weight decay $10^{-4}$, batch 64, 1{,}500 updates; SIGReg integrates over 17 points
in $[-5,5]$. The encoder is frozen before PPO. The last logged PPO blocks contain 199{,}680 actual
interactions for the requested 200{,}000 budget. Seed JSONs preserve episode outcomes and PPO
curves, text logs preserve training diagnostics. No encoder or policy checkpoints, initial source
hash, or independent predictive evaluation against persistence were saved in this campaign. The
experiment README specifies reproduction and the limitations of its training rank diagnostic.
Its generated comparison now uses ACS2-ego without prior; the original archived terminal table
used the obsolete RGB \texttt{full} agent and is retained as historical output, not the reference.\par
\emph{Exploratory MPS campaigns}:
\path{experiments/E12_spatial_minigrid/duel_predictors.py}, seeds 42, 123 and 7, log
\path{artifacts/logs/E12_original/duel_predictors_seeds42-123-7.log}.
The archived earlier RGB rerun is
\path{artifacts/logs/E12_original/subgoal_rgb_highlightFalse_seeds42-123-7.log}.
The earlier XCSR prototype and script snapshots are under
\path{artifacts/logs/E12_original/J16_proto/}. MPS runs are not bit-reproducible; snapshots and
recorded hashes identify their scripts, not deterministic numerical outcomes.\par
Software recorded for the campaigns: Python 3.14.7, PyTorch 2.15.0, Gymnasium 1.4.0,
MiniGrid 3.3.0 and NumPy 2.5.5, on an Apple M1 Pro. Repository:
\url{https://github.com/osagit/OS-JEPA}. The 2004 robotics thesis is cited by its bibliographic
metadata; its intended deposit location \path{archive/dea_2004/} is not yet populated, and no
available thesis scan is asserted.\par}

\end{document}